%% file: main.tex
\documentclass[10pt,twocolumn,letterpaper]{article}

\usepackage[pagenumbers]{iccv}   %

\usepackage[T1]{fontenc}
\usepackage[utf8]{inputenc}
\usepackage{microtype}

\usepackage{amsfonts}
\usepackage{mathtools}
\usepackage{bm}

\usepackage{algorithm}
\usepackage{algpseudocode}

\usepackage{multirow}
\usepackage{tabularx}

\usepackage{siunitx}

\definecolor{iccvblue}{rgb}{0.21,0.49,0.74}
\usepackage[pagebackref,breaklinks,colorlinks,allcolors=iccvblue]{hyperref}
\hypersetup{
  pdftitle={LiZARD: Probabilistic Implicit LiDAR Mapping with Non-Carving Distance Priors},
  pdfauthor={Matthew McDermott}
}

\graphicspath{{figures/generated/}{figures/static/}}

\input{macros}

\def\paperID{*****} %
\def\confName{ICCV}
\def\confYear{2027}

\title{LiZARD: Probabilistic Implicit LiDAR Mapping with Non-Carving Distance Priors}

\author{Matthew McDermott\\
{\tt\small mcdermatt@gmail.com}
}

\begin{document}

\twocolumn[{%
  \renewcommand\twocolumn[1][]{#1}%
  \maketitle
  \begin{center}
    \captionsetup{type=figure}
    \begin{subfigure}[t]{0.49\textwidth}
      \centering
      \includegraphics[width=\linewidth]{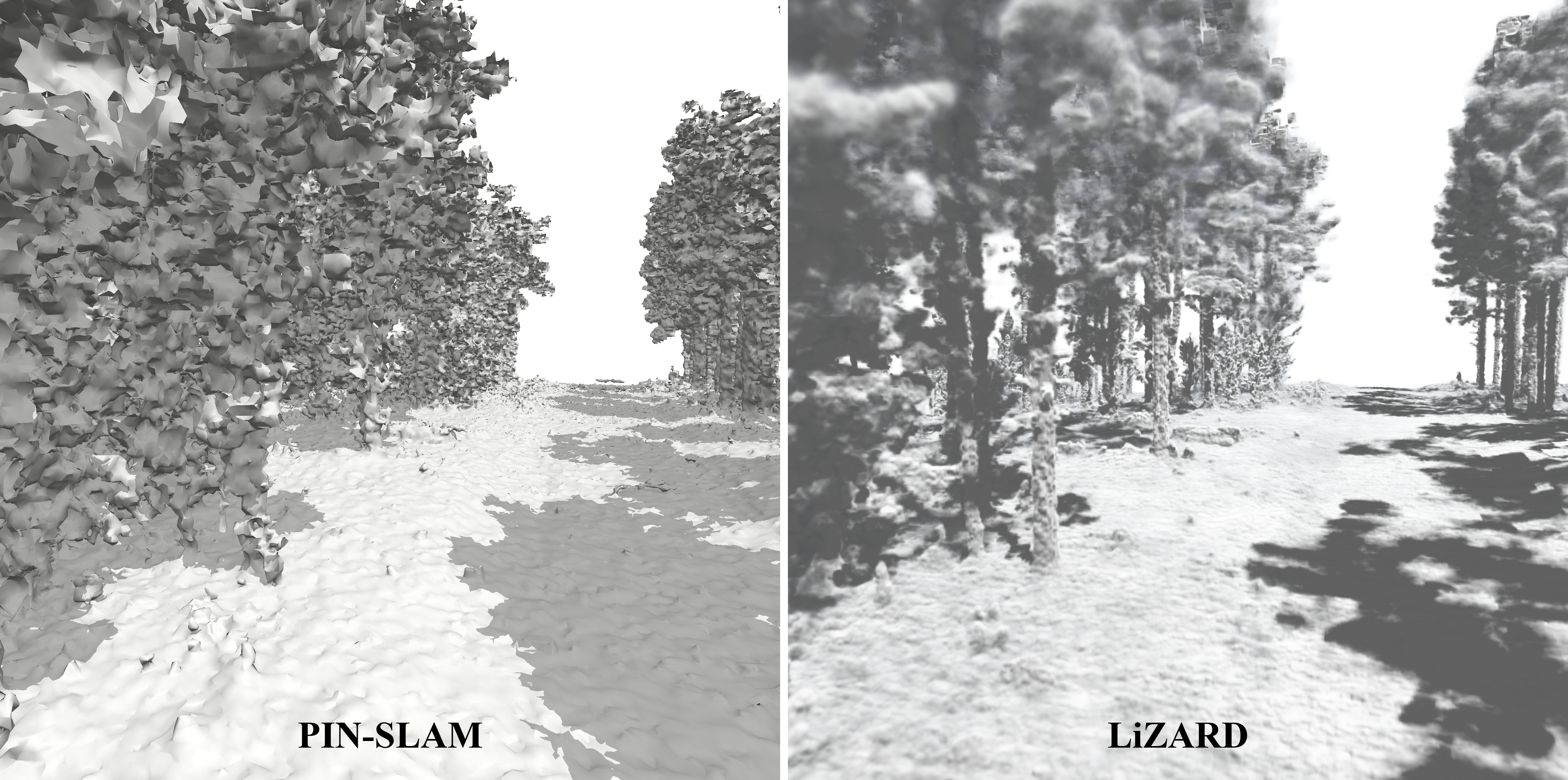}
      \caption{Unstructured forest (Evo, Finland~\parencite{oh2024forests}; PIN-SLAM: $383.6\,\si{\mega\byte}$ vs.\ \method{}-HD: $62.6\,\si{\mega\byte}$)}
      \label{fig:teaser_evo}
    \end{subfigure}%
    \hfill
    \begin{subfigure}[t]{0.49\textwidth}
      \centering
      \includegraphics[width=\linewidth]{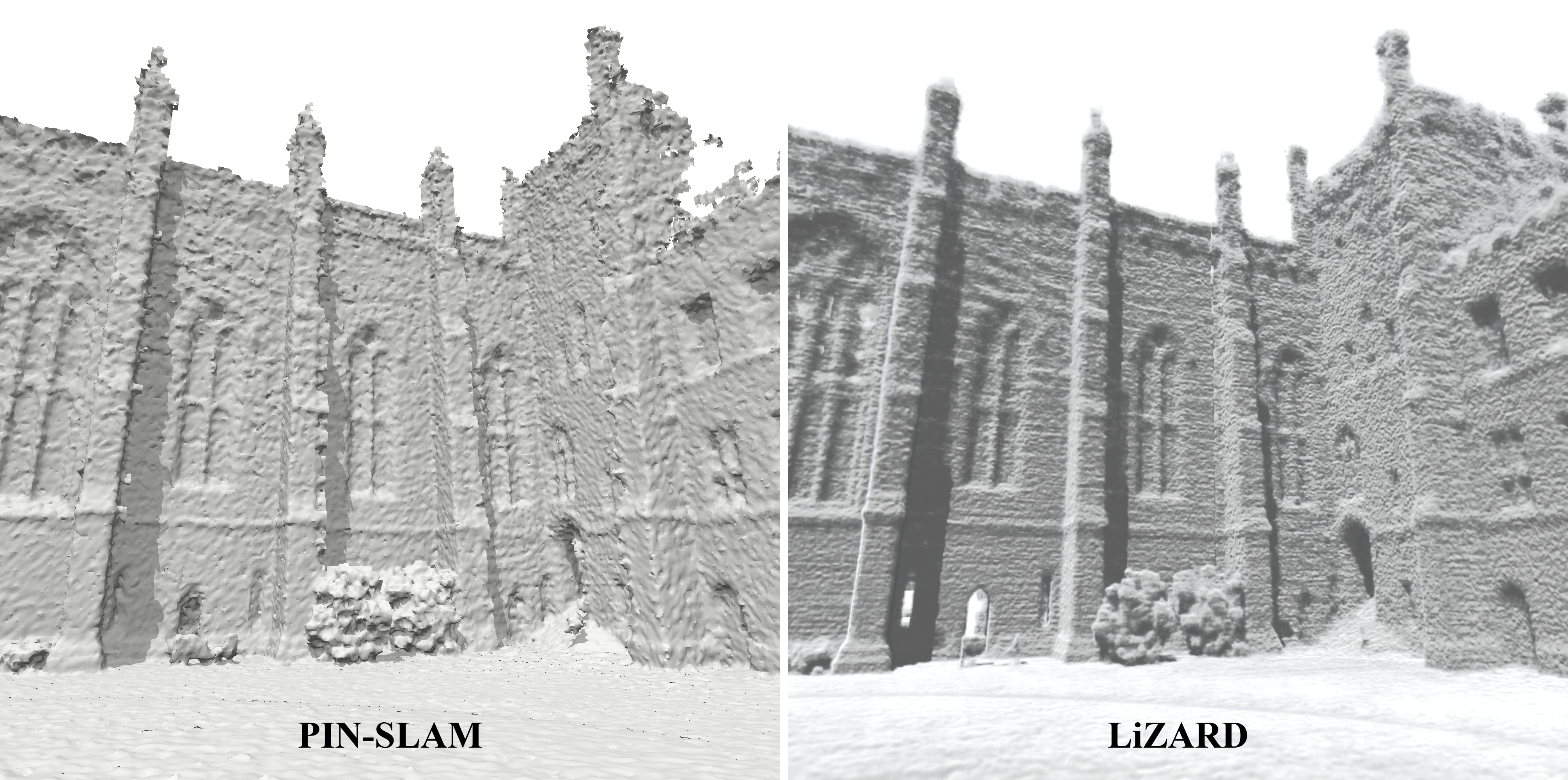}
      \caption{Structured architecture (Oxford Spires \texttt{new-college-03}~\parencite{tao2026oxfordspires}; PIN-SLAM: $223.4\,\si{\mega\byte}$ vs.\ \method{}-HD: $86.4\,\si{\mega\byte}$)}
      \label{fig:teaser_nc03}
    \end{subfigure}
    \caption{\textbf{Cross-regime LiDAR mapping accuracy: \method{}-HD vs.\ PIN-SLAM ($0.15\,\si{\meter}$)~\parencite{pan2024pinslam}.} Across both \textbf{(a)}~unstructured, porous coniferous forest and \textbf{(b)}~structured historic stone architecture, \method{}'s hybrid non-carving UDF and probabilistic hazard field preserves individual tree trunks, multi-layer foliage, crisp stone masonry, and recessed architectural detail, whereas signed-distance meshes collapse canopies into opaque blobs or exhibit bumpy surface artifacts.}
    \label{fig:teaser}
  \end{center}%
  \vspace{-0.4em}
}]

\begin{abstract}

\input{sections/abstract}

\end{abstract}

\input{sections/introduction}

\input{sections/probabilistic_mapping_and_representation_tradeoffs}
\input{sections/algorithm}
\input{sections/experiments}
\input{sections/conclusion}

{
    \small
    \bibliographystyle{ieeenat_fullname}
    \bibliography{references}
}

\clearpage
\appendix
\input{sections/appendix}

\end{document}

%% file: macros.tex
\newcommand{\method}{LiZARD}

\newcommand{\vect}[1]{\bm{#1}}
\newcommand{\mat}[1]{\mathbf{#1}}
\newcommand{\set}[1]{\mathcal{#1}}

\newcommand{\R}{\mathbb{R}}

\newcommand{\SE}[1]{\mathrm{SE}(#1)}

\newcommand{\cframe}[1]{\{\mathcal{#1}\}}
\newcommand{\T}[2]{{}^{#1}\mat{T}_{#2}}
\newcommand{\trans}[2]{{}^{#1}\vect{t}_{#2}}

\DeclarePairedDelimiter{\abs}{\lvert}{\rvert}
\DeclarePairedDelimiter{\norm}{\lVert}{\rVert}
\DeclarePairedDelimiterX{\inner}[2]{\langle}{\rangle}{#1, #2}

\DeclareMathOperator*{\argmin}{arg\,min}

\providecommand{\parencite}[1]{\cite{#1}}

%% file: sections/abstract.tex
Robust 3D mapping across structured and unstructured environments remains a critical bottleneck for autonomous systems, as existing LiDAR representations struggle to balance sharp surfaces, porous foliage, compact memory, and loop-closable scaling.
We present \textbf{\method{}} (Implicit \textbf{Li}DAR Mapping with Probabilistic Ha\textbf{zard} Fields), pairing a coarse, non-carving unsigned distance field (UDF) with a continuous local hazard field via a multi-resolution hash grid and frozen zero-shot decoder.
The UDF eliminates empty-space search and free-space hash collisions without carving thin structures, while the hazard field captures sub-voxel solid surfaces, porous multi-return foliage, and ray drop.
Anchoring each submap to a mutable keyframe pose via 3D Voronoi routing prevents capacity saturation and catastrophic forgetting while enabling zero-retrain $\SE{3}$ loop closure.
With one unified configuration, \method{} achieves state-of-the-art LiDAR-only reconstruction across five real-world environments and matches or outperforms multi-modal LiDAR+RGB baselines at $4.4$--$13.7\times$ smaller maps and $11.8$--$47.0\times$ faster training.
\newline
Code: \href{https://github.com/mcdermatt/LiZARD}{github.com/mcdermatt/LiZARD}.

%% file: sections/introduction.tex
\section{Introduction}
\label{sec:introduction}

Accurate, compact 3D LiDAR mapping is a foundational capability for autonomous systems, underpinning motion planning, global relocalization, map-based tracking, and closed-loop sensor simulation.
To be practical for long-term autonomy, however, a LiDAR map representation must satisfy a demanding set of criteria simultaneously: it must achieve centimeter-level fidelity on solid surfaces while faithfully modeling porous volumetric geometry, maintain a compact memory footprint, build and render rapidly, scale incrementally along long trajectories without catastrophic forgetting, and deform cleanly under SLAM loop closures.
Crucially, real-world deployments rarely stay within a single geometric regime---autonomous vehicles and field robots routinely transition between \emph{structured environments} (buildings, roads, and planar walls) and \emph{unstructured or porous environments} (containing vegetation, dense foliage, wire fences, and glass), where existing representations typically trade one regime off against the other (\cref{fig:teaser}).

Classical explicit representations struggle to meet these requirements simultaneously.
Retaining raw point clouds or keyframe scans preserves every observed return verbatim, but memory grows unboundedly with trajectory length and provides neither a continuous surface model nor explicit free-space reasoning.
Volumetric occupancy grids and octrees such as OctoMap~\parencite{hornung2013octomap} compress scans into probabilistic voxels, yet incur severe memory overhead at fine spatial resolution, suffer discretization artifacts, and---like truncated signed distance field (TSDF) fusion~\parencite{curless1996volumetric,vizzo2022vdbfusion}---carve free space along pass-through rays, eroding thin branches, fences, and glass whenever pass-through rays outnumber hits.
Implicit neural SDF methods~\parencite{zhong2023shine,pan2024pinslam,pan2025pings} substantially improve compactness and surface smoothness, and point-based formulations such as PIN-SLAM~\parencite{pan2024pinslam} support rigid loop-closure deformation.
Yet signed distance fields fundamentally assume watertight, closed surfaces with a well-defined inside and outside; in porous, non-watertight vegetation, single-valued zero-level sets either drop sparse canopy geometry or collapse multi-layer foliage into opaque walls.
Incorporating multi-modal RGB supervision (e.g., PINGS~\parencite{pan2025pings}) can further degrade close-range foliage geometry due to camera--LiDAR parallax and occlusion mismatch.

Volumetric neural implicit fields inspired by NeRF~\parencite{mildenhall2020nerf,tao2023lidarnerf,huang2023nfl,zheng2024lidar4d} avoid watertight surface assumptions by accumulating density along rays, but supervising expected return depth under $L_2$ loss collapses multi-modal returns---such as rays passing through glass or porous foliage before striking a background surface---into erroneous ``phantom surfaces'' in free space.
PLiNK~\parencite{mcdermott2025plink} addresses this multi-return ambiguity by modeling a continuous probabilistic hazard (extinction) field whose Beer--Lambert integral defines the full per-ray return cumulative distribution function (CDF), capturing both sharp surface steps and smooth volumetric ramps.
Despite its strong geometric accuracy, encoding an entire scene inside a single monolithic coordinate MLP with hierarchical neural proposal networks~\parencite{barron2022mipnerf360} introduces four practical bottlenecks:
(i) locating sharp interfaces via neural proposal marching requires hundreds to thousands of network evaluations per ray, making both training and novel-view rendering slow;
(ii) a fixed global MLP suffers capacity saturation on large, complex forest trajectories;
(iii) sequential online updates risk catastrophic forgetting; and
(iv) as a global world-coordinate field, it cannot incorporate SLAM pose-graph loop closures without retraining from scratch.
Meanwhile, explicit 3D Gaussian Splatting methods for LiDAR~\parencite{giacomini2025splatloam,jiang2025gslidar,zhou2025lidarrt,chen2024lidargs,hess2025splatad} offer fast rasterization and direct geometric editability, but rely on large collections of discrete anisotropic primitives---leading to heavy memory footprints, range-image projection collisions in dense multi-layer canopies, and degraded geometric precision across mixed outdoor scenes.

Many of the sampling and scalability compromises in neural implicit LiDAR mapping are inherited from image-based inverse rendering, where scene depth is unknown and must be discovered through expensive neural proposal networks.
With LiDAR, however, direct 3D range measurements immediately bound where interfaces can and cannot exist.
Unsigned distance fields (UDFs)~\parencite{chibane2020ndf} naturally represent open, thin, and non-watertight structures without inside/outside sign assumptions, yet coarse explicit UDFs alone lack sub-voxel precision, partial-occupancy reasoning, and probabilistic multi-return modeling.
To combine the strengths of both paradigms, we introduce \textbf{\method{}} (Implicit \textbf{Li}DAR Mapping with Probabilistic Ha\textbf{zard} Fields), which pairs an explicit, coarse \emph{non-carving local UDF} with a continuous \emph{probabilistic implicit hazard field}---parameterized by a multi-resolution hash grid~\parencite{muller2022instant} and a frozen, zero-shot hazard decoder---so that each directly resolves the other's primary limitation (\cref{fig:teaser}).
By accumulating only positive hit envelopes without free-space carving, the UDF preserves thin structures while guiding multi-band sphere tracing~\parencite{hart1996sphere} across empty air and enforcing hard density gating so free-space hash collisions cannot corrupt the extinction field; in turn, the implicit hazard field resolves fine sub-voxel geometry, multi-return CDFs, and $K$-invariant ray-drop prediction.
Anchoring each local UDF and hash grid to a mutable keyframe pose routed via a 3D Voronoi diagram~\parencite{turki2022meganerf} enables incremental, loop-closable mapping without catastrophic forgetting or retraining.

\noindent In summary, our main contributions are:
\begin{itemize}
  \item \textbf{Hybrid Non-Carving UDF and Probabilistic Hazard Field:} We pair a non-carving local UDF with a continuous Beer--Lambert hazard field, using multi-band sphere tracing and hard UDF density gating to eliminate neural proposal overhead and free-space hash collisions ($4$--$16\times$ smaller hash tables), while enabling train--test knot decoupling ($K_{\text{train}} = 24 \to K_{\text{eval}} = 128$) and post-training 8-bit map quantization.
  \item \textbf{Zero-Shot Frozen Decoder and $K$-Invariant Ray-Drop Head:} We demonstrate that a lightweight hazard decoder pretrained once on a disjoint environment transfers zero-shot across unseen architectures and dense forests with zero per-dataset hyperparameter tuning, paired with an integral 3D-grounded ray-drop head invariant to both knot count $K$ and rigid pose updates.
  \item \textbf{Incremental, Loop-Closable Voronoi Submaps:} Decomposing the scene into keyframe-local submaps routed by a Voronoi diagram prevents capacity saturation and geometric catastrophic forgetting by construction, enabling rigid $\SE{3}$ loop closure with zero retraining or UDF reconstruction.
  \item \textbf{Unified Cross-Regime Performance:} Across five real-world benchmarks spanning dense arboretums, deciduous and coniferous forests, and historic stone architecture, \method{} ranks first among all LiDAR-only methods using a single unified hyperparameter configuration---rendering $5$--$7\times$ faster than PLiNK while matching or outperforming multi-modal LiDAR+RGB baselines at a fraction of their map size and build time.
\end{itemize}

%% file: sections/probabilistic_mapping_and_representation_tradeoffs.tex
\section{Probabilistic Mapping and Representation Tradeoffs}
\label{sec:probabilistic_mapping_and_representation_tradeoffs}

\begin{figure}[t]
  \centering
  \includegraphics[width=\columnwidth]{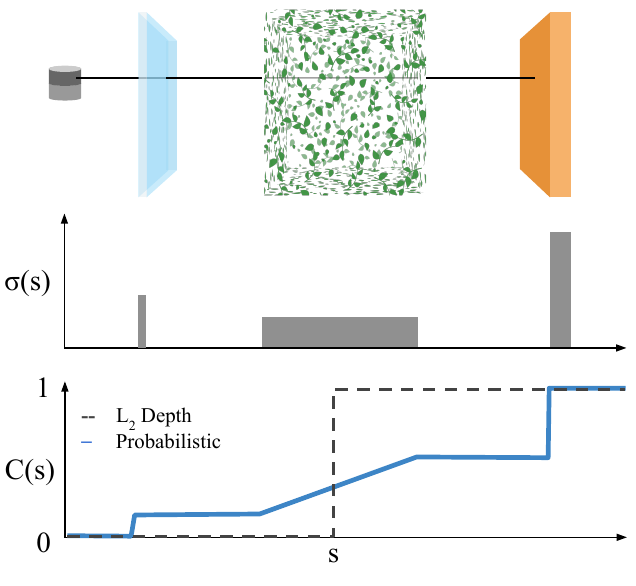}
  \caption{Probabilistic LiDAR return formulation along a ray of distance $s$.
    \textbf{Top:} A LiDAR ray passes through a semi-transparent glass pane,
    volumetric foliage, and an opaque wall.
    \textbf{Middle:} The underlying hazard field $\sigma(s)$ combines sharp
    surface impulses at the glass pane and wall with broad volumetric support
    across the foliage.
    \textbf{Bottom:} Integrating $\sigma(s)$ yields the probabilistic return CDF
    $C(s) = 1 - \exp\!\left(-\int_0^s \sigma(u)\,du\right)$ (solid blue),
    capturing both sharp partial-return steps and smooth volumetric ramps,
    whereas $L_2$ depth regression (dashed) collapses multi-modal returns onto
    a single surface somewhere in the middle of the foliage.}
  \label{fig:probabilistic_mapping}
\end{figure}

\paragraph{Expected-Depth vs.\ Probabilistic Ray Accumulation.}
Standard neural implicit LiDAR approaches~\parencite{tao2023lidarnerf,huang2023nfl,zheng2024lidar4d} adapt NeRF volume rendering~\parencite{mildenhall2020nerf} by
accumulating an expected return depth along a ray as an alpha-composited weighted sum over $n$
sample distances $t_p$:
\begin{equation}
  D = \sum_{p = 1}^{n} w_p t_p,
  \label{eq:getD}
\end{equation}

\noindent Generally this depth output, $D$, is then used directly to calculate $L_2$ depth loss against observed returns $\{d_r\}_{r=1}^{R}$:

\begin{equation}
  D_{\text{NeRF}}^* = \argmin_D \sum_{r=1}^{R} (d_{r} - D)^2.
  \label{eq:NeRFoptimization}
\end{equation}
When rays pass through partially occluding or semi-transparent structures such as glass or foliage---or when multiple scattering surfaces fall within a LiDAR's finite conical beam---repeated range measurements along a single view direction become probabilistic and multi-modal~\parencite{rife2025characterizing}. Minimizing
\cref{eq:NeRFoptimization} collapses these distinct returns toward their mean,
producing erroneous ``phantom surfaces''~\parencite{mcdermott2025plink} that can
fall in free space between true objects or collapse multiple surfaces into one
(dashed curve in \cref{fig:probabilistic_mapping}).

In contrast, PLiNK~\parencite{mcdermott2025plink} reframes ray accumulation as a
probabilistic return model rather than spatial depth interpolation. Given a ray
with origin $\vect{x}_0$ and unit direction $\hat{\vect{\lambda}}$, a neural
field predicts the local hazard (extinction) rate along ray distance $s$:
\begin{equation}
  \sigma(s; \vect{x}_0, \hat{\vect{\lambda}}) = F(\vect{x}_0 + s\hat{\vect{\lambda}}, \hat{\vect{\lambda}}).
  \label{eq:sigmaFromF}
\end{equation}
Integrating $\sigma(s)$ along the ray yields the cumulative distribution
function (CDF) $C(s)$ of a LiDAR return occurring within distance $s$, which is
evaluated numerically over $J$ discrete ray intervals $\{\delta\gamma_j\}_{j=1}^{J}$ spanning $[0, s]$:
\begin{equation}
  \begin{aligned}
    C(s)
    &= 1 - \exp\!\left(-\int_{0}^{s} \sigma(\gamma)\,d\gamma\right) \\
    &\approx 1 - \exp\!\left(-\sum_{j=1}^{J} \sigma_j \delta\gamma_j\right)
    = 1 - \prod_{j=1}^{J} e^{-\sigma_j \delta\gamma_j}.
  \end{aligned}
  \label{eq:betterC}
\end{equation}

Instead of calculating loss from expected depth directly, the field is supervised over the sensor horizon $[0, s_{\max}]$ against
shifted Heaviside step functions $u(s - d_r)$ constructed at each observed return $d_r$:

\begin{equation}
  \mathcal{L}_C = \sum_{r=1}^{R} \int_{0}^{s_{\max}} \bigl(u(s - d_r) - C(s)\bigr)^2 \, ds,
  \label{eq:ourOptimization}
\end{equation}

\noindent Stochastic LiDAR ranges can be rendered via inverse-CDF sampling:

\begin{equation}
  D_{\text{render}}(\vect{x}_0, \hat{\vect{\lambda}}) = C^{-1}(x; \vect{x}_0, \hat{\vect{\lambda}}), \qquad x \sim \mathcal{U}(0, 1),
  \label{eq:ourDist}
\end{equation}

\noindent or deterministically via a fixed quantile (e.g., the median $x = 0.5$). As illustrated in \cref{fig:probabilistic_mapping}, this representation captures both sharp multi-return steps and smooth volumetric ramps without creating phantom surfaces, yielding higher reconstruction accuracy than deterministic depth-regression baselines in complex environments~\parencite{mcdermott2025plink}.

\paragraph{Interpolation vs.\ Sampling Efficiency.}
Avoiding spatial interpolation in \cref{eq:betterC,eq:ourOptimization},
however, introduces a fundamental sampling bottleneck. Because $C(s)$ only
increases at the discrete intervals $\delta\gamma_j$ where $\sigma_j$ is
evaluated, the model can only place surfaces at the exact locations where the
network is queried. Representing sharp surface boundaries without blurring
therefore requires very dense sampling (small $\delta\gamma_j$) tightly
concentrated around scene interfaces.
To achieve optimal performance, PLiNK's hierarchical model required millimeter-scale sampling throughout tested volumes, resulting in thousands of network calls per ray.
While PLiNK adopts the
proposal and refinement networks of Mip-NeRF~360~\parencite{barron2022mipnerf360} to focus
samples along each ray, learning where interfaces lie purely through neural
proposal queries limits online mapping, and hinders the system from being robust to pose changes from loop closure during mapping. In
\cref{sec:algorithm}, we address this bottleneck by guiding ray sampling
directly around geometric interfaces.

%% file: sections/algorithm.tex
\section{Algorithm}
\label{sec:algorithm}

We now detail the three components of \method{} that address the sampling and scalability bottlenecks in \cref{sec:probabilistic_mapping_and_representation_tradeoffs}:
UDF-guided knot sampling and hard density gating (\cref{subsec:knot_sampling}),
hash-grid feature encoding with a frozen zero-shot hazard decoder and $K$-invariant ray-drop head (\cref{subsec:features_decoding}), and
Voronoi-routed keyframe submaps for incremental, loop-closable mapping (\cref{subsec:incremental_loop_closure}).

\subsection{Efficient Knot Sampling}
\label{subsec:knot_sampling}

For each ray emanating from the sensor within a local submap frame $\cframe{F}_i$, we allocate a fixed budget of $K$ knot points $\{k_m\}_{m=1}^{K}$ along the ray interval $[s_{\min}, s_{\max}]$ to evaluate the return CDF in \cref{eq:betterC}.

\begin{figure}[t]
  \centering
  \includegraphics[width=\columnwidth]{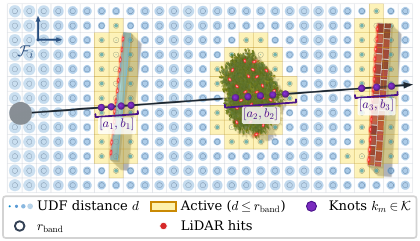}
  \caption{Top-down orthographic schematic of UDF-guided knot placement along a LiDAR ray $s$ in a local submap frame $\cframe{F}_i$, containing the same scene geometry as in \cref{fig:probabilistic_mapping}. Observed returns (red) are binned into voxels and activate all nearby UDF voxels within $r_{\text{band}}$ of the nearest occupied voxel center (highlighted yellow), forming three active bands $[a_1, b_1]$, $[a_2, b_2]$, and $[a_3, b_3]$ across a semi-transparent glass pane, a porous shrub, and an opaque brick wall where knots $k_m \in \set{K}$ (purple) are distributed while empty space is skipped.}
  \label{fig:udf_knot_placement}
\end{figure}

\paragraph{Non-Carving Local UDF.}
Given the raw LiDAR returns assigned to local frame $\cframe{F}_i$, we bin occupied hits into a dense 3D voxel grid (marking any voxel with $\ge 1$ return) and compute its 3D Euclidean distance transform~\parencite{sramek2000fast}.
Unlike signed distance fields, which require watertight closed surfaces to define an inside/outside sign, an unsigned distance field (UDF) naturally represents open, thin, and non-watertight outdoor structures such as foliage, fences, and single-sided walls~\parencite{chibane2020ndf}.
Critically, unlike OctoMap~\parencite{hornung2013octomap} or TSDF fusion~\parencite{curless1996volumetric,vizzo2022vdbfusion}---which carve free space along every pass-through ray and consequently erase thin branches, wire fences, and glass when pass-through rays outnumber hits---our UDF accumulates only the positive hit envelope and \emph{never carves free space}.
Instead, the UDF provides a conservative geometric envelope of candidate interfaces while delegating partial occupancy and multi-return probabilities entirely to the learned hazard field.
Using a dense local grid also gives constant-time $O(1)$ distance lookups on GPU without sparse tree traversal.

\paragraph{Multi-Band Sphere Tracing.}
To locate all candidate interfaces along a ray without marching voxel-by-voxel across tens of meters of empty air, we apply multi-band sphere tracing~\parencite{hart1996sphere} over the precomputed UDF (\cref{fig:udf_knot_placement}).
At each ray position $\vect{p}(t)$, the queried UDF value $d(\vect{p}(t))$ is a guaranteed lower bound on the distance to the nearest observed return in any direction, defining an empty sphere of radius $d$ around $\vect{p}(t)$.
Whenever $d(\vect{p}(t)) > r_{\text{band}}$, the ray leaps forward in a single step by $\Delta t = \max(d - \delta_{\text{safe}},\, \Delta t_{\text{fine}})$, crossing open space in a handful of lookups while guaranteed never to overshoot a surface.
Whenever $d(\vect{p}(t)) \le r_{\text{band}}$, traversal switches to fine increments $\Delta t_{\text{fine}}$ to record the entry and exit $[a_n, b_n]$ of the $n$-th active band before resuming empty-space leaps up to $s_{\max}$.

\paragraph{Knot Allocation, Hard UDF Gating, and Train--Test Decoupling.}
Given the discovered active bands $\{[a_n, b_n]\}_{n=1}^{B}$, we allocate $90\%$ of the $K$ knots across the active bands in proportion to $\sqrt{b_n - a_n}$ (with stratified jitter during training) and reserve the remaining $10\%$ linearly across free space.
Square-root band weighting prevents wide volumetric regions (such as deep foliage) from starving thin solid surfaces (such as glass panes or walls) along the same ray.
Empty-space floaters are suppressed directly by \emph{hard UDF density gating}: wherever $d(\vect{x}) > r_{\text{band}}$ inside the local submap bounds, we set $\sigma(\vect{x}) = 0$ explicitly.
Reserving $10\%$ of knots in free space is therefore not required for space carving, but provides informative empty-air samples for the ray-drop classifier (\cref{subsec:features_decoding}).

Because the Beer--Lambert integral (\cref{eq:betterC}) integrates a continuous, $K$-independent 3D hazard field, training and inference do not require the same knot budget.
During training, we use $K_{\text{train}} = 24$ knots (with stratified jitter across overlapping rays, plus $8$ local hit-refinement knots around the observed return) to maximize throughput.
At inference time, we increase the budget to $K_{\text{eval}} = 128$ knots with zero retraining, achieving centimeter-level sampling resolution across every active surface band.
Unlike neural proposal pipelines~\parencite{barron2022mipnerf360} where ground-truth-guided training samples can cause train--test distribution shift, these $8$ refinement knots introduce no leakage: the hash grid and frozen decoder query only 3D coordinates $\vect{x}_m$, the UDF guarantees active-band coverage of every observed surface at inference (where $K_{\text{eval}} = 128$ recovers the same centimeter-level resolution without knowing the return range), and the ray-drop head (\cref{subsec:features_decoding}) is evaluated strictly on the unrefined UDF knots.

\subsection{Learnable Features, Zero-Shot Decoding, and Ray-Drop Prediction}
\label{subsec:features_decoding}

\paragraph{Multi-Resolution Hash Grid with Hard UDF Gating.}
Across the $K - 1$ intervals defined by knots $\{k_m\}_{m=1}^{K}$, let $s_m = \tfrac{1}{2}(k_m + k_{m+1})$ and $\Delta s_m = k_{m+1} - k_m$ denote the $m$-th interval midpoint and width.
At each 3D midpoint $\vect{x}_m = \vect{x}_0 + s_m \hat{\vect{\lambda}}$, we query a multi-resolution 3D hash grid~\parencite{muller2022instant} with $L=12$ resolution levels and $2$ learnable features per level, yielding a $24$-dimensional multi-scale feature vector $\vect{h}_m \in \R^{24}$.
Whereas Fourier positional encodings in coordinate MLPs~\parencite{mildenhall2020nerf,tancik2020fourier} are bandwidth-limited and tend to smooth out thin structures, a multi-resolution hash grid directly resolves sharp geometric discontinuities such as tree trunks, twigs, and stone moldings.
Furthermore, because hard UDF density gating restricts active hazard evaluation to the thin $r_{\text{band}} = 0.50\,\si{\meter}$ shell around observed returns (typically $<3\%$ of the local volume), hash collisions occurring in empty space cannot corrupt the extinction field.
Combined with multi-scale disambiguation across the $L$ levels, this allows \method{} to operate with $4$--$16\times$ smaller per-keyframe hash tables than image-based neural fields with graceful accuracy degradation (\cref{sec:app_hash_ablation}).

\paragraph{Zero-Shot Frozen Density Decoder.}
The queried hash features $\vect{h}_m$ are mapped to a scalar hazard rate $\sigma_m \ge 0$ by a single lightweight MLP decoder (one hidden layer of width $64$).
Crucially, inspired by fixed-decoder neural implicit mapping~\parencite{zhu2022niceslam,zhong2023shine,pan2024pinslam}, this hazard decoder is pretrained once on a disjoint environment and \emph{frozen} across all submaps and target benchmarks.
Freezing a single shared decoder has three practical advantages: (i) newly spawned submaps optimize only their local hash tables, accelerating convergence; (ii) evaluating all rays through one shared MLP avoids per-chunk MLP launches and CUDA synchronization stalls; and (iii) sharing identical decoder weights enforces consistent hazard semantics across submap boundaries.

\paragraph{$K$-Invariant 3D-Grounded Ray-Drop Prediction.}
Non-returning rays (e.g., open sky or absorbing/grazing surfaces) are classified by a single shared per-scene ray-drop MLP~\parencite{tao2023lidarnerf,huang2023nfl,zheng2024lidar4d,mcdermott2025plink} trained jointly with the hash tables while the density decoder remains frozen.
Rather than relying only on the 1-D scalar hazard output of the frozen decoder, the ray-drop head aggregates the raw multi-scale hash features $\vect{h}_m$ directly along the ray via two $K$-invariant integrals:
\begin{equation}
  \vect{h}_{\text{pooled}} = \sum_{m=1}^{K-1} \Delta C_m \, \vect{h}_m,
  \qquad
  \vect{h}_{\text{mean}} = \frac{\sum_{m=1}^{K-1} \Delta s_m \, \vect{h}_m}{\sum_{m=1}^{K-1} \Delta s_m},
  \label{eq:raydrop_pool}
\end{equation}
where $\Delta C_m = C_m - C_{m-1}$ is the return probability mass in interval $m$ and $\Delta s_m$ is its length.
These pooled vectors are concatenated with the total accumulated probability $C_{\max}$, $\Delta s$-integrated UDF/range scalars (active-band path length, UDF proximity, and expected range), and the sensor origin and Fourier-encoded ray direction~\parencite{tancik2020fourier} expressed in the nearest keyframe's local frame $\cframe{F}_i$.
Because every input is either a $\Delta C$- or $\Delta s$-weighted integral over the ray, the ray-drop head is invariant to changing $K_{\text{train}} = 24 \to K_{\text{eval}} = 128$; and because it grounds ray drop in multi-scale 3D scene structure and keyframe-local ray geometry rather than global world coordinates, it adapts to sensor-specific dropout while remaining invariant to rigid loop-closure pose updates.
At inference time, rays with predicted hit probability $p_{\text{hit}} < 0.5$ are suppressed as non-returns prior to evaluating \cref{eq:ourDist}.

\paragraph{Supervision and Post-Training 8-Bit Quantization.}
For a batch of $N_B$ rays with binary return indicators $y_b \in \{0, 1\}$, observed ranges $r_b^*$, predicted piecewise-linear CDFs $C_b(s)$, and predicted hit probabilities $p_{\text{hit},b}$, let $\ell_{\text{CRPS},b} = \int_{0}^{s_{\max}} \bigl(y_b\, u(s - r_b^*) - C_b(s)\bigr)^2 \, ds$ denote the exact continuous CRPS integral~\parencite{gneiting2007strictly,mcdermott2025plink} (supervising hitting rays against $u(s - r_b^*)$ and non-returning sky rays against $0$).
Local hash tables and the shared ray-drop head are trained end-to-end under the composite objective
\begin{equation}
  \begin{aligned}
    \mathcal{L}
    &= \sqrt{\frac{1}{N_B}\sum_{b=1}^{N_B} \ell_{\text{CRPS},b} + \varepsilon}
     + \frac{\lambda_{\text{sky}}}{N_{\text{sky}}}\!\sum_{b:\,y_b=0}\! C_b(s_{\max})^2 \\
    &\quad + \lambda_{\text{drop}}\,\mathcal{L}_{\text{BCE}}(p_{\text{hit}}, y)
     + \mathcal{L}_{\text{reg}},
  \end{aligned}
  \label{eq:composite_loss}
\end{equation}
where $N_{\text{sky}} = \sum_b (1 - y_b)$, the $\lambda_{\text{sky}}$ term penalizes residual terminal opacity on non-returning sky rays, $\mathcal{L}_{\text{BCE}}$ is binary cross-entropy on ray-drop labels, and $\mathcal{L}_{\text{reg}}$ comprises lightweight 3D curvature and fine-level hash $\ell_2$ regularizers (\cref{sec:appendix}).
After training, we quantize the map for compact storage and inference: hash tables use per-keyframe \texttt{uint8} affine quantization~\parencite{jacob2018quantization,takikawa2022variable}, and UDF grids use square-root \texttt{uint8} encoding over $[0, d_{\max}]$ ($d_{\max} = 32\,\si{\meter}$) to preserve precision near surfaces ($d \approx 0$); mixed-precision master-weight details appear in \cref{sec:appendix}.

\subsection{Incremental Mapping and Loop Closure}
\label{subsec:incremental_loop_closure}

\begin{figure}[t]
  \centering
  \includegraphics[width=\columnwidth]{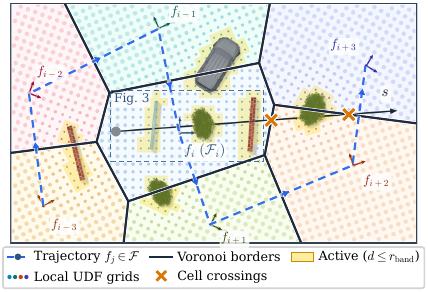}
  \caption{Overhead view of a LiDAR ray crossing Voronoi cell boundaries alongside an example trajectory of keyframes $f_i \in \set{F}$.}
  \label{fig:voronoi_trajectory}
\end{figure}

To scale to large trajectories and support SLAM loop closure without retraining~\parencite{tang2023mipsfusion,liso2024loopyslam,pan2024pinslam}, \method{} decomposes the world into a set of keyframe-anchored local submaps $\set{F} = \{f_1, \dots, f_M\}$ spawned along the trajectory (\cref{fig:voronoi_trajectory}).
Each keyframe $f_i$ carries a mutable rigid pose $\T{W}{F_i} \in \SE{3}$ and owns an independent local hash table and local UDF grid defined strictly in its local coordinate frame $\cframe{F}_i$.

\paragraph{Voronoi Ray Routing.}
A single LiDAR ray in world coordinates may span up to $45\,\si{\meter}$ and cross multiple keyframe regions.
Instead of rendering per-submap chunks separately and post-blending them~\parencite{tancik2022blocknerf}, we partition space via the Voronoi diagram of keyframe centers~\parencite{turki2022meganerf}: every UDF query during sphere tracing and every knot midpoint $\vect{x}_m$ during hazard evaluation is routed to its nearest keyframe $f_i = \argmin_{f \in \set{F}} \norm{\vect{x}_m - \trans{W}{F}}_2$ and transformed into $\cframe{F}_i$ via $\T{W}{F_i}^{-1}$.
To guarantee empty-space sphere-tracing steps in $\cframe{F}_i$ never leap across a Voronoi bisector and overshoot geometry owned by an adjacent keyframe $f_j$, steps are bounded by $\Delta t = \min(\Delta t_{\text{UDF}},\, d_{\text{vor}} + \tfrac{1}{2}\Delta t_{\text{fine}})$ using the exact bisector distance lower bound $d_{\text{vor}}(\vect{p}) = \tfrac{1}{2}\bigl(\norm{\vect{p} - \trans{W}{F_j}}_2 - \norm{\vect{p} - \trans{W}{F_i}}_2\bigr)$ to the second-nearest keyframe $f_j$ (while leaving points outside a cell's local UDF bounds ungated).
Because the Beer--Lambert optical depth $\sum_m \sigma_m \Delta s_m$ is additive and all keyframes share the same frozen hazard decoder, the return CDF integrates seamlessly across Voronoi cell boundaries in a single pass with no cross-chunk blending.

\paragraph{Preventing Catastrophic Forgetting.}
Pairing a frozen shared density decoder (\cref{subsec:features_decoding}) with keyframe-isolated local hash tables and Voronoi routing eliminates geometric catastrophic forgetting by construction: as new keyframes are spawned along the trajectory, gradient updates remain strictly confined to active local submaps and cannot perturb previously mapped regions or induce cross-region hash collisions.
Because the explicit UDF accumulates only positive hits without free-space carving, subsequent pass-through rays likewise cannot erase previously captured thin structures (online streaming replay details in \cref{sec:appendix}).

\paragraph{Zero-Retrain Rigid $\SE{3}$ Loop Closure.}
Because every local UDF, hash table, and keyframe-local ray-drop input is anchored to its owning keyframe frame $\cframe{F}_i$, incorporating a pose-graph loop closure requires \emph{zero} gradient updates, UDF rebuilds, or map reconstruction.
Updating the map simply overwrites the keyframe pose buffers $\T{W}{F_i}$ (and their cached inverses) on GPU, so that subsequent ray routing immediately queries the corrected world geometry with bit-exact local fidelity.

%% file: sections/experiments.tex
\section{Experiments}
\label{sec:experiments}

\begin{table*}[t]
  \centering
  \caption{Held-out novel-pose evaluation across the three \textbf{vegetation and forest benchmarks}: BotanicGarden \texttt{1018\_00}~\cite{liu2024botanicgarden} (77 poses), Wytham Woods (125 poses), and Evo, Finland (200 poses)~\cite{oh2024forests}. All \method{} tiers are post-training 8-bit quantized (3-sample CDF rendering). Time is training/map-build time (s/m). Full 11-column per-dataset tables appear in \Cref{sec:app_full_benchmarks}.}
  \label{tab:bench_forests}
  \footnotesize
  \setlength{\tabcolsep}{2.3pt}
  \begin{tabular}{@{}l c rrrr rrrr rrrr@{}}
    \toprule
    & Loop & \multicolumn{4}{c}{BotanicGarden \texttt{1018\_00}} & \multicolumn{4}{c}{Wytham Woods} & \multicolumn{4}{c}{Evo, Finland} \\
    \cmidrule(lr){3-6} \cmidrule(lr){7-10} \cmidrule(lr){11-14}
    Method & Cl. & C-$\ell_1$$\downarrow$ & F@10$\uparrow$ & MB & Time & C-$\ell_1$$\downarrow$ & F@10$\uparrow$ & MB & Time & C-$\ell_1$$\downarrow$ & F@10$\uparrow$ & MB & Time \\
    \midrule
    \textbf{\method{}-HD} (8-bit)        & Yes & \textbf{12.18} & \textbf{69.31} & 14.9 & 2.6m & \textbf{19.78} & \textbf{53.96} & 68.5 & 5.8m & \textbf{17.55} & \textbf{56.70} & 62.6 & 15.2m \\
    \textbf{\method{}-Standard} (8-bit)  & Yes & 13.30 & 65.66 & 3.3  & 1.5m & 22.78 & 47.09 & 15.1 & 2.3m & 19.47 & 51.82 & 13.8 & 5.8m \\
    \textbf{\method{}-Fast} (8-bit)      & Yes & 15.91 & 58.40 & \textbf{1.6} & 27.6s & 30.66 & 31.51 & 7.1 & 38.3s & 23.01 & 45.09 & 6.5 & 1.5m \\
    \midrule
    PLiNK~\cite{mcdermott2025plink}                & No  & 15.38 & 59.25 & 1.7   & 19.2m & 33.67 & 32.34 & \textbf{1.7} & 18.0m & 28.76 & 32.44 & \textbf{1.7} & 18.0m \\
    OctoMap ($0.20\,\si{\meter}$)~\cite{hornung2013octomap} & No & 20.03 & 41.14 & 66.6  & 2.5s & 30.77 & 37.00 & 682.2 & \textbf{3.6s} & 26.88 & 38.49 & 398.9 & 12.6s \\
    PIN-SLAM ($0.15\,\si{\meter}$)~\cite{pan2024pinslam}    & Yes & 37.57 & 50.46 & 108.2 & 1.7m & 63.27 & 40.14 & 386.8 & 4.7m & 83.97 & 29.88 & 383.6 & 5.9m \\
    Splat-LOAM (Hi-Res)~\cite{giacomini2025splatloam}       & Yes & 58.62 & 17.35 & 5.0   & 5.0m & 57.84 & 21.71 & 47.2  & 10.8m & 95.51 & 13.24 & 45.7 & 14.0m \\
    VDB-Fusion ($0.20\,\si{\meter}$)~\cite{vizzo2022vdbfusion} & No & 117.17 & 23.82 & 16.2 & \textbf{1.8s} & 84.24 & 31.23 & 84.4  & 6.0s & 130.05 & 19.35 & 108.9 & \textbf{8.4s} \\
    GS-LiDAR (30k)~\cite{jiang2025gslidar}                  & No  & 236.21 & 2.79  & 769.4 & 43.9m & 159.50 & 8.35 & 653.9 & 33.2m & 263.30 & 1.85  & 1200.8 & 157.9m \\
    \midrule
    PINGS (LiDAR + Stereo RGB)~\cite{pan2025pings}          & Yes & 71.80 & 37.29 & 204.0 & 122.1m & ---   & ---   & ---   & --- & ---    & ---   & --- & --- \\
    \midrule
    \textit{Raw training scans (\texttt{fp32} XYZ)}         & --- & ---   & ---   & \textit{176.9} & --- & ---   & ---   & \textit{231.3} & --- & ---    & ---   & \textit{651.7} & --- \\
    \bottomrule
  \end{tabular}
\end{table*}

\begin{figure*}[t]
  \centering
  \includegraphics[width=\textwidth]{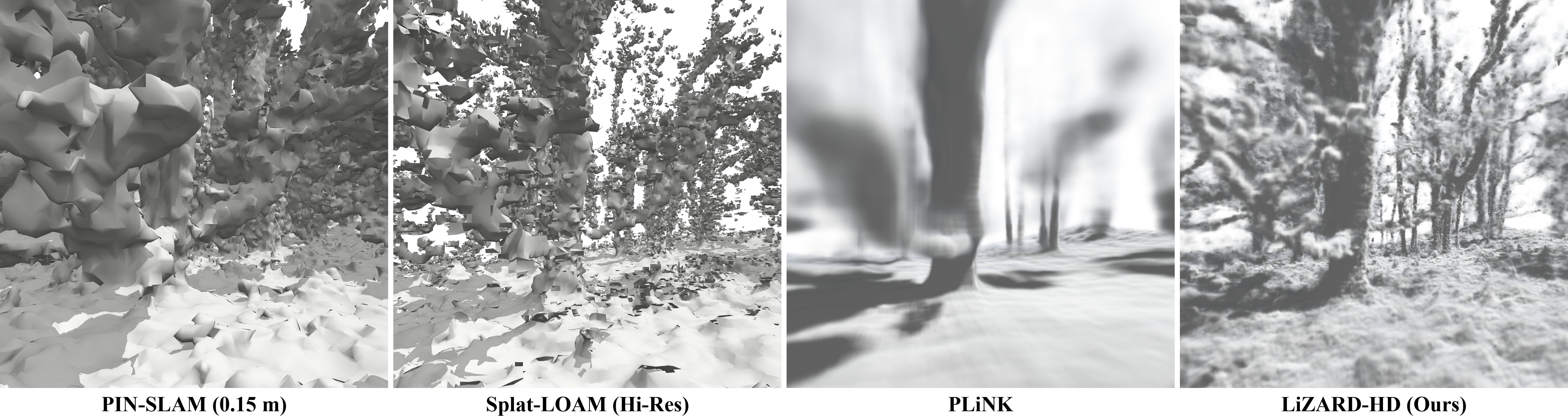}
  \caption{\textbf{Qualitative cross-paradigm comparison on Wytham Woods~\cite{oh2024forests}} rendered from a matched novel viewpoint ($62^\circ$ FOV, matched sun lighting and fog). From left to right: \textbf{PIN-SLAM ($0.15\,\si{\meter}$)}~\cite{pan2024pinslam} collapses porous deciduous canopy into watertight clay-like blobs ($63.27\,\si{\centi\meter}$ C-$\ell_1$, $386.8\,\si{\mega\byte}$); \textbf{Splat-LOAM (Hi-Res)}~\cite{giacomini2025splatloam} (TSDF mesh fused from rendered 2DGS keyframe depth maps) fragments trunks, branches, and canopy into jagged, discontinuous surface shards ($57.84\,\si{\centi\meter}$, $47.2\,\si{\mega\byte}$); \textbf{PLiNK}~\cite{mcdermott2025plink} suffers monolithic global-MLP capacity saturation, retaining only low-frequency ground and coarse trunk silhouettes while smearing away fine branches and foliage ($33.67\,\si{\centi\meter}$, $1.7\,\si{\mega\byte}$, no loop closure); and \textbf{\method{}-HD (Ours)} recovers crisp foreground and background trunks, forest-floor understory, and delicate multi-layer canopy geometry ($19.78\,\si{\centi\meter}$, $68.5\,\si{\mega\byte}$, loop-closable).}
  \label{fig:wytham_qualitative}
\end{figure*}

\begin{table*}[t]
  \centering
  \caption{Held-out novel-pose evaluation on the two \textbf{Oxford Spires architectural benchmarks}~\cite{tao2026oxfordspires}: \texttt{bodleian-library-02} (pure historic stone architecture, 98 poses) and \texttt{new-college-03} (architecture + parkland, 129 poses). PINGS~\cite{pan2025pings} additionally uses $3\times$ synchronized RGB cameras. Time is training/map-build time (s/m). Full 11-column tables appear in \Cref{sec:app_full_benchmarks}.}
  \label{tab:bench_architecture}
  \footnotesize
  \setlength{\tabcolsep}{4.2pt}
  \begin{tabular}{@{}l c rrrrr rrrrr@{}}
    \toprule
    & Loop & \multicolumn{5}{c}{Oxford Spires \texttt{bodleian-library-02}} & \multicolumn{5}{c}{Oxford Spires \texttt{new-college-03}} \\
    \cmidrule(lr){3-7} \cmidrule(lr){8-12}
    Method & Cl. & C-$\ell_1$$\downarrow$ & F@10$\uparrow$ & p50$\downarrow$ & MB & Time & C-$\ell_1$$\downarrow$ & F@10$\uparrow$ & p50$\downarrow$ & MB & Time \\
    \midrule
    \textbf{\method{}-HD} (8-bit)        & Yes & \textbf{11.05} & \textbf{74.67} & \textbf{4.20} & 89.4 & 4.2m & \textbf{12.13} & 71.29 & 5.08 & 86.4 & 5.1m \\
    \textbf{\method{}-Standard} (8-bit)  & Yes & 12.95 & 65.88 & 5.89 & 19.7 & 1.7m & 14.42 & 66.12 & 5.98 & 19.1 & 2.1m \\
    \textbf{\method{}-Fast} (8-bit)      & Yes & 14.43 & 60.81 & 5.74 & 9.3  & 27.9s & 18.37 & 55.31 & 7.92 & 8.9 & 27.6s \\
    \midrule
    PLiNK~\cite{mcdermott2025plink}                & No  & 12.46 & 64.88 & 6.15 & \textbf{1.7} & 19.1m & 12.53 & 63.05 & 7.43 & \textbf{1.7} & 18.1m \\
    PIN-SLAM ($0.15\,\si{\meter}$)~\cite{pan2024pinslam}    & Yes & 16.37 & 73.58 & 4.46 & 218.6 & 2.7m & 15.00 & 70.17 & 5.44 & 223.4 & 3.0m \\
    OctoMap ($0.20\,\si{\meter}$)~\cite{hornung2013octomap} & No  & 17.79 & 50.34 & 11.00 & 745.4 & \textbf{3.1s} & 24.09 & 45.76 & 12.66 & 831.6 & 3.8s \\
    VDB-Fusion ($0.20\,\si{\meter}$)~\cite{vizzo2022vdbfusion} & No & 22.80 & 67.75 & 5.25 & 41.5 & 3.9s & 18.51 & 65.91 & 6.10 & 36.5 & \textbf{3.6s} \\
    Splat-LOAM (Hi-Res)~\cite{giacomini2025splatloam}       & Yes & 28.94 & 27.98 & 19.74 & 21.6 & 8.8m & 30.77 & 32.61 & 18.46 & 57.7 & 13.2m \\
    GS-LiDAR (30k)~\cite{jiang2025gslidar}                  & No  & 141.52 & 13.33 & 100.95 & 662.2 & 35.2m & 117.03 & 14.72 & 97.65 & 652.3 & 33.4m \\
    \midrule
    PINGS (LiDAR + $3\times$ RGB)~\cite{pan2025pings}       & Yes & ---   & ---   & ---   & ---   & --- & 14.94 & \textbf{71.72} & \textbf{5.03} & 383.6 & 60.2m \\
    \midrule
    \textit{Raw training scans (\texttt{fp32} XYZ)}         & --- & ---   & ---   & ---   & \textit{144.5} & --- & ---   & ---   & ---   & \textit{167.7} & --- \\
    \bottomrule
  \end{tabular}
\end{table*}

We evaluate \method{} against classical, implicit neural SDF, and Gaussian-splatting LiDAR mapping baselines across five real-world benchmarks spanning dense arboretum canopies (BotanicGarden~\cite{liu2024botanicgarden}), deciduous and coniferous forests (Oxford Dense Forests~\cite{oh2024forests}: Wytham Woods and Evo, Finland), and historic stone architecture (Oxford Spires~\cite{tao2026oxfordspires}). All methods are trained on the same 80\% training poses ($\text{pose\_idx} \bmod 5 \neq 2$) and evaluated on the remaining 20\% held-out novel poses under a unified ray-casting protocol: every method is queried along identical held-out LiDAR rays and scored against the full raw held-out 3D point clouds (protocol details in \cref{sec:appendix}). On the two benchmarks with synchronized RGB imagery (BotanicGarden \texttt{1018\_00}~\cite{liu2024botanicgarden} and Oxford Spires \texttt{new-college-03}~\cite{tao2026oxfordspires}), we also benchmark \textbf{PINGS}~\cite{pan2025pings} with LiDAR+RGB supervision (on LiDAR-only datasets, PINGS reduces to PIN-SLAM~\cite{pan2024pinslam}). For the closest probabilistic neural baseline, \textbf{PLiNK}~\cite{mcdermott2025plink}, we evaluate our corrected PyTorch re-implementation.\footnote{We corrected minor quadrature and inverse-CDF sampling discrepancies relative to the public TensorFlow release, improving PLiNK's courtyard score from $9.11$ to $8.65\,\si{\centi\meter}$ C-$\ell_1$ ($90.46\% \to 91.01\%$ F@20) for a stronger baseline.}

\subsection{Implementation Details}
\label{sec:exp_implementation}

\paragraph{Unified Cross-Dataset Setup.}
\emph{Every architectural, sampling, loss, and optimization hyperparameter is held strictly identical across all five benchmarks} with zero per-dataset tuning; all timings are measured on a single NVIDIA RTX~3090 GPU. Keyframes spawn every $18.0\,\si{\meter}$ ($\pm 28.0\,\si{\meter}$ local bounds, $L{=}12$ hash grid with $2$ features/level, finest resolution $2560$, $\approx 2.19\,\si{\centi\meter}$ pitch), with matched sphere-tracing/gating radius $r_{\text{band}} = 0.50\,\si{\meter}$ ($90\%$ active-band knots, $8$ training hit-refinement knots, $K_{\text{eval}} = 128$). To verify true zero-shot transfer, a weight-decayed density decoder pretrained on Oxford Spires (\texttt{new-college-03}) is frozen and applied zero-shot to all three vegetation datasets, while a Wytham Woods decoder is applied zero-shot to both architectural benchmarks. Maps are trained with \texttt{Adam} (\texttt{fp32} master weights, \texttt{bfloat16} mixed precision, \texttt{torch.compile}) using Root-CRPS plus ray-drop BCE ($\lambda_{\text{drop}} = 1.0$, $\lambda_{\text{sky}} = 0.5$) and evaluated after post-training 8-bit quantization across three unified operating tiers:
\textbf{\method{}-HD} ($2^{16}$ hash/KF, $112^3$ UDF, $K_{\text{train}}{=}24$, batch $4{,}096$, $8$~ep),
\textbf{\method{}-Standard} ($2^{14}$ hash/KF, $64^3$ UDF, $K_{\text{train}}{=}24$, batch $4{,}096$, $5$~ep), and
\textbf{\method{}-Fast} ($2^{13}$ hash/KF, $48^3$ UDF, $K_{\text{train}}{=}16$, batch $16{,}384$, $2$~ep; sub-$10\,\si{\mega\byte}$ on every benchmark).

\paragraph{Evaluation Metrics.}
Following the PLiNK~\cite{mcdermott2025plink} novel-view LiDAR evaluation protocol, we evaluate reconstructed 3D point clouds against the full raw held-out 3D LiDAR scans using five geometric metrics and two ray-level range metrics:
\textbf{Completion (Comp, $\si{\centi\meter}\!\downarrow$)} is the mean nearest-neighbor Euclidean distance from each ground-truth point to the reconstructed cloud;
\textbf{Accuracy (Acc, $\si{\centi\meter}\!\downarrow$)} is the mean nearest-neighbor distance from each reconstructed point to the ground-truth cloud;
\textbf{Chamfer-$\ell_1$ (C-$\ell_1$, $\si{\centi\meter}\!\downarrow$)} is their symmetric mean $\tfrac{1}{2}(\text{Comp} + \text{Acc})$;
and \textbf{F@10 / F@20 ($\%\!\uparrow$)} are the harmonic means of precision and recall at $10\,\si{\centi\meter}$ and $20\,\si{\centi\meter}$ distance thresholds.
At the individual ray level, \textbf{p50 ($\si{\centi\meter}\!\downarrow$)} measures the median absolute range error $\abs{\hat{r} - r^*}$ across matched hitting rays (using the predicted CDF median for probabilistic methods), while \textbf{W1 ($\si{\centi\meter}\!\downarrow$)} measures the exact continuous 1-Wasserstein distance $\int_0^{s_{\max}} \abs{C(s) - u(s - r^*)}\,ds$ between the predicted return CDF and the shifted empirical return step function (reducing to $\abs{\hat{r} - r^*}$ for deterministic single-return methods).
For probabilistic methods (\method{} and PLiNK), we report both 3-sample stochastic inverse-CDF rendering (\cref{eq:ourDist}, which captures multi-return foliage distributions) and deterministic 1-sample median rendering ($x = 0.5$).

\subsection{Dense Vegetation and Forest Environments}
\label{sec:exp_forests}

\Cref{tab:bench_forests} summarizes held-out novel-pose reconstruction across the three vegetation benchmarks (full 11-column tables including Comp, Acc, F@20, p50, W1, and 1-sample median sub-rows appear in \Cref{sec:app_full_benchmarks}), and \cref{fig:wytham_qualitative} qualitatively contrasts all four mapping paradigms from a matched novel viewpoint in Wytham Woods. \method{}-HD leads every competing method in both C-$\ell_1$ and F@10 across all three forests---widening its margin over PLiNK~\cite{mcdermott2025plink} most sharply in large volumetric forests ($-13.9\,\si{\centi\meter}$ C-$\ell_1$ / $+21.6\%$ F@10 on Wytham Woods; $-11.2\,\si{\centi\meter}$ / $+24.3\%$ on Evo Finland), where PLiNK's monolithic global MLP saturates---while \method{}-Fast achieves sub-$10\,\si{\mega\byte}$ maps in $27.6\,\si{\second}$--$1.5\,\si{\minute}$ that still outperform OctoMap, PIN-SLAM, Splat-LOAM, VDB-Fusion, and GS-LiDAR. Notably, on BotanicGarden \texttt{1018\_00}, adding stereo RGB supervision in PINGS~\cite{pan2025pings} degrades geometry relative to LiDAR-only PIN-SLAM ($71.80$ vs.\ $37.57\,\si{\centi\meter}$ C-$\ell_1$): the $26$--$39\,\si{\centi\meter}$ stereo camera--LiDAR baseline introduces severe close-range parallax along narrow foliage trails, and RGB depth consistency pulls the SDF into opaque canopy walls ($3.86\text{M}$ vs.\ $1.68\text{M}$ vertices) that prematurely block behind-canopy LiDAR returns.

\subsection{Urban and Historic Stone Architecture}
\label{sec:exp_architecture}

\begin{figure*}[t]
  \centering
  \includegraphics[width=\textwidth]{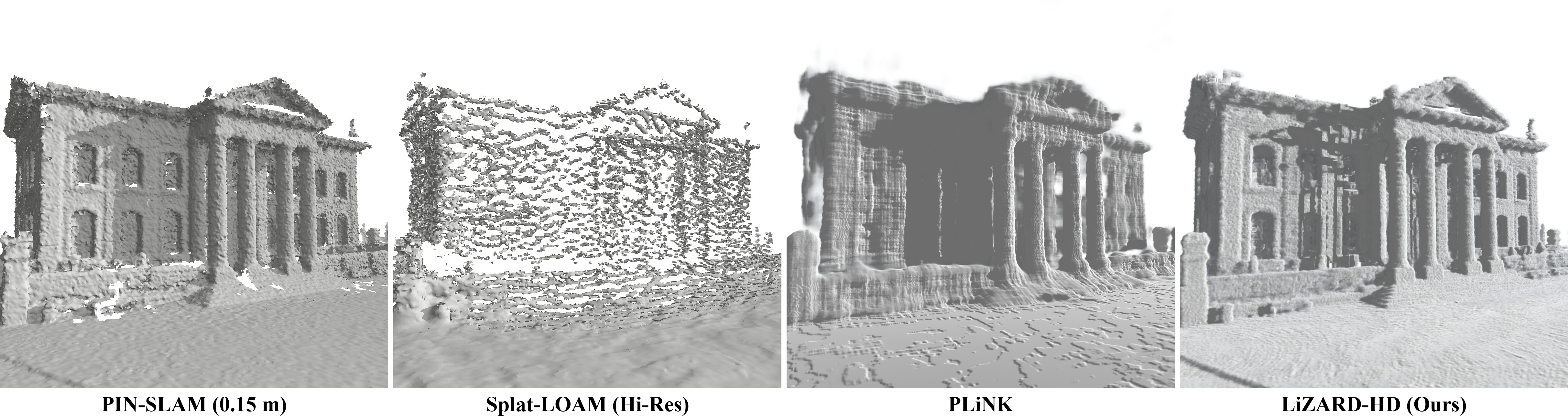}
  \caption{\textbf{Qualitative cross-paradigm comparison on Oxford Spires \texttt{bodleian-library-02}~\cite{tao2026oxfordspires}} from a matched novel viewpoint ($55^\circ$ FOV, matched lighting). From left to right: \textbf{PIN-SLAM ($0.15\,\si{\meter}$)}~\cite{pan2024pinslam} exhibits lumpy masonry, a ragged roofline, and missing patches along the steps ($16.37\,\si{\centi\meter}$ C-$\ell_1$, $218.6\,\si{\mega\byte}$); \textbf{Splat-LOAM (Hi-Res)}~\cite{giacomini2025splatloam} (TSDF mesh fused from 2DGS depth maps) recovers a smooth ground plane but fragments the facade and columns into discontinuous scan-line ribbons ($28.94\,\si{\centi\meter}$, $21.6\,\si{\mega\byte}$); \textbf{PLiNK}~\cite{mcdermott2025plink} captures coarse silhouettes but suffers global-MLP saturation, producing rippled walls and blurred corners and window recesses ($12.46\,\si{\centi\meter}$, $1.7\,\si{\mega\byte}$, no loop closure); and \textbf{\method{}-HD (Ours)} recovers sharp columns, crisp window frames and rooflines, clean steps, and a smooth foreground ($11.05\,\si{\centi\meter}$, $89.4\,\si{\mega\byte}$, loop-closable).}
  \label{fig:bodleian_qualitative}
\end{figure*}

\Cref{tab:bench_architecture} reports held-out novel-pose evaluation on both Oxford Spires architectural benchmarks, and \cref{fig:bodleian_qualitative} qualitatively contrasts all four mapping paradigms on \texttt{bodleian-library-02}. To isolate performance across the structured-to-unstructured spectrum within a single trajectory, \Cref{tab:nc03_zones} breaks down \texttt{new-college-03} into its three constituent zones: the enclosed stone \emph{Front Quad Courtyard} (43 poses), the mixed stone-and-hedgerow \emph{Garden Quad Corridor} (20 poses), and the tree-lined \emph{Parkland Mound Loop} (66 poses). Even on pure stone masonry in the courtyard, deterministic 1-sample \method{}-HD ($6.90\,\si{\centi\meter}$ C-$\ell_1$, $82.57\%$ F@10) outperforms both LiDAR-only PIN-SLAM ($9.22\,\si{\centi\meter}$, $80.51\%$) and $3\times$ RGB-supervised PINGS ($8.71\,\si{\centi\meter}$, $82.23\%$), showing that probabilistic modeling does not sacrifice sharp surface precision. As vegetation enters along the corridor and parkland, deterministic SDF/TSDF meshes degrade rapidly, whereas \method{}-HD leads every mesh baseline across all three zones. Across all five benchmarks in \Cref{tab:bench_forests,tab:bench_architecture}, \method{}-HD also outperforms PLiNK in both C-$\ell_1$ and F@10 while replacing dense $32{+}128$ neural proposal evaluations with UDF sphere tracing and keyframe-anchored hash grids, yielding $5$--$7\times$ faster rendering ($67$--$141$ vs.\ $387$--$804\,\si{\milli\second}$/scan) and faster training ($2.6$--$15.2\,\si{\minute}$ for \method{}-HD and $27.6\,\si{\second}$--$1.5\,\si{\minute}$ for \method{}-Fast vs.\ $18.0$--$19.2\,\si{\minute}$).

\begin{table}[t]
  \centering
  \caption{Per-zone breakdown of \textbf{Oxford Spires \texttt{new-college-03}} across its three constituent environments, reporting C-$\ell_1$ ($\si{\centi\meter}\!\downarrow$) and F@10 ($\%\!\uparrow$).}
  \label{tab:nc03_zones}
  \scriptsize
  \setlength{\tabcolsep}{2.8pt}
  \begin{tabular}{@{}l cc cc cc@{}}
    \toprule
    & \multicolumn{2}{c}{Courtyard (43)} & \multicolumn{2}{c}{Garden (20)} & \multicolumn{2}{c}{Parkland (66)} \\
    \cmidrule(lr){2-3} \cmidrule(lr){4-5} \cmidrule(lr){6-7}
    Method & C-$\ell_1$ & F@10 & C-$\ell_1$ & F@10 & C-$\ell_1$ & F@10 \\
    \midrule
    \textbf{\method{}-HD} (3-samp.) & 6.91 & 81.75 & 8.30 & 78.66 & 16.69 & 62.24 \\
    \quad \textit{1-sample median}  & \textbf{6.90} & \textbf{82.57} & \textbf{8.26} & \textbf{80.02} & 18.15 & 60.17 \\
    \midrule
    PLiNK~\cite{mcdermott2025plink}           & 8.65  & 73.00 & 9.91  & 72.47 & \textbf{15.84} & 53.70 \\
    PINGS (RGB)~\cite{pan2025pings}           & 8.71  & 82.23 & 13.23 & 78.66 & 19.52 & \textbf{62.77} \\
    PIN-SLAM (0.15\,m)~\cite{pan2024pinslam}  & 9.22  & 80.51 & 13.59 & 77.92 & 19.19 & 61.09 \\
    VDB-Fusion~\cite{vizzo2022vdbfusion}      & 10.77 & 78.73 & 20.02 & 72.38 & 23.10 & 55.60 \\
    \bottomrule
  \end{tabular}
\end{table}

\subsection{Zero-Retrain \texorpdfstring{$\SE{3}$}{SE(3)} Loop Closure}
\label{sec:exp_loop_closure}

To verify rigid $\SE{3}$ map deformation without retraining (\cref{subsec:incremental_loop_closure}), we inject smooth trajectory drift (up to $1.5\,\si{\meter}$ translation and $3.0^\circ$ yaw) into every \method{}-HD map's keyframe pose buffers and apply a single pose-graph correction across all $M$ keyframes (25 held-out poses per dataset). As shown in \Cref{tab:loop_closure}, uncompensated drift collapses F@10 to $16.9$--$30.5\%$, whereas overwriting the GPU keyframe pose buffers and cached inverses takes $1.31$--$6.64\,\si{\milli\second}$ and restores \emph{bit-exact} pre-drift C-$\ell_1$ and F@10 with zero gradient updates or UDF rebuilds---a capability unavailable to monolithic global-MLP maps such as PLiNK~\cite{mcdermott2025plink} without full retraining.

\begin{table}[t]
  \centering
  \caption{Zero-retrain rigid $\SE{3}$ loop-closure verification on \method{}-HD across all five benchmarks (up to $1.5\,\si{\meter}$ / $3.0^\circ$ injected drift, 25 held-out poses). Overwriting the $M$ keyframe pose buffers restores bit-exact pre-drift C-$\ell_1$ ($\si{\centi\meter}\!\downarrow$) and F@10 ($\%\!\uparrow$) in milliseconds.}
  \label{tab:loop_closure}
  \scriptsize
  \setlength{\tabcolsep}{2.4pt}
  \begin{tabular}{@{}l r r cc cc@{}}
    \toprule
    & & Update & \multicolumn{2}{c}{With Drift} & \multicolumn{2}{c}{After Closure (Exact)} \\
    \cmidrule(lr){4-5} \cmidrule(lr){6-7}
    Dataset & $M$ & (ms) & C-$\ell_1$ & F@10 & C-$\ell_1$ & F@10 \\
    \midrule
    BotanicGarden  & 5  & 1.31 & 39.87 & 25.29 & \textbf{11.77} & \textbf{70.29} \\
    Wytham Woods   & 23 & 4.82 & 46.28 & 16.93 & \textbf{18.91} & \textbf{55.24} \\
    Evo Finland    & 21 & 4.25 & 43.11 & 17.62 & \textbf{16.92} & \textbf{56.72} \\
    Bodleian~02    & 30 & 5.61 & 36.10 & 29.55 & \textbf{9.65}  & \textbf{75.06} \\
    New College~03 & 29 & 6.64 & 33.94 & 30.53 & \textbf{12.98} & \textbf{71.23} \\
    \bottomrule
  \end{tabular}
\end{table}

\subsection{Ablation Study}
\label{sec:exp_ablations}

\begin{table}[tb]
  \centering
  \caption{Core architectural ablations: hard UDF gating (\texttt{new-college-03}, 5\,ep), frozen zero-shot decoder transfer ($2^{15}$ hash, 4\,ep), and post-training 8-bit quantization (\method{}-HD). Full sweeps appear in \Cref{sec:ablations}.}
  \label{tab:main_ablations}
  \scriptsize
  \setlength{\tabcolsep}{2.2pt}
  \begin{tabular}{@{}l rrr@{}}
    \toprule
    Ablation / Variant & C-$\ell_1$$\downarrow$ & F@10$\uparrow$ & Note / Size \\
    \midrule
    \multicolumn{4}{@{}l}{\textit{Hard UDF Density Gating (\texttt{new-college-03})}} \\
    No UDF gate ($75\%$ active)          & 14.84 & 69.08 & Acc $20.81$\,cm \\
    \textbf{Hard UDF gate ($95\%$ active)} & \textbf{13.80} & \textbf{70.61} & Acc $\mathbf{14.53}$\,cm \\
    \midrule
    \multicolumn{4}{@{}l}{\textit{Frozen Zero-Shot Density Decoder}} \\
    NC03: Joint from scratch             & \textbf{16.56} & \textbf{69.85} & --- \\
    NC03: Frozen \texttt{nc03\_wd}       & 16.60 & 69.84 & in-domain \\
    NC03: Frozen \texttt{wytham\_wd}     & 16.89 & 68.80 & forest$\to$stone \\
    Wytham: Frozen NC03 (unreg.)         & 25.12 & 45.15 & $\norm{\vect{W}}_F{=}69.8$ \\
    Wytham: \textbf{Frozen \texttt{nc03\_wd}} & \textbf{23.49} & \textbf{48.97} & $\norm{\vect{W}}_F{=}17.5$ \\
    \midrule
    \multicolumn{4}{@{}l}{\textit{Post-Training 8-Bit Quantization (\method{}-HD vs.\ \texttt{fp16})}} \\
    Bodleian~02 (8-bit)                  & \textbf{11.10} ($+0.04$) & \textbf{74.64} & $89.4$\,MB ($2.0\times$) \\
    Evo Finland (8-bit)                  & \textbf{17.57} ($+0.46$) & \textbf{56.79} & $62.6$\,MB ($2.0\times$) \\
    \bottomrule
  \end{tabular}
\end{table}

\Cref{tab:main_ablations} summarizes the core architectural ablations; full sweeps (including the 62-run hash/UDF Pareto frontier and optional 3D RGB color extension) appear in \Cref{sec:ablations}.
\textbf{Hard UDF density gating} eliminates empty-space hash-collision floaters directly, cutting Accuracy error by $-6.28\,\si{\centi\meter}$ ($20.81 \to 14.53\,\si{\centi\meter}$) and C-$\ell_1$ by $-1.04\,\si{\centi\meter}$ while concentrating knots inside active bands.
\textbf{Freezing a weight-decayed density decoder} matches joint from-scratch training on \texttt{new-college-03} ($16.60$ vs.\ $16.56\,\si{\centi\meter}$) and transfers zero-shot across domains (forest $\to$ stone within $+0.33\,\si{\centi\meter}$); regularizing decoder weight norm via \texttt{AdamW} ($\norm{\vect{W}}_F$: $69.84 \to 17.45$) improves zero-shot stone $\to$ forest transfer by $-1.63\,\si{\centi\meter}$ C-$\ell_1$ ($+3.82\%$ F@10).
\textbf{Post-training 8-bit quantization} halves map memory ($2.0\times$ reduction) across all five datasets while incurring only $+0.04$--$0.18\,\si{\centi\meter}$ C-$\ell_1$ on architectural/mixed/deciduous scenes ($+0.46\,\si{\centi\meter}$ on Evo).

%% file: sections/conclusion.tex
\section{Conclusion}
\label{sec:conclusion}

We presented \method{}, a probabilistic implicit 3D LiDAR mapping framework that bridges structured architectural environments and unstructured, porous vegetation within a single representation.
By pairing an explicit, coarse non-carving local UDF with a continuous Beer--Lambert hazard field over Voronoi-routed keyframe submaps, each component directly resolves the other's primary bottleneck: direct LiDAR range measurements bound candidate interfaces to eliminate neural proposal marching and empty-space hash collisions without carving thin structures, while a multi-resolution hash grid, frozen zero-shot density decoder, and $K$-invariant ray-drop head recover sub-voxel solid surfaces, calibrated multi-return foliage distributions, and compact 8-bit quantized maps.
Evaluated with a single unified hyperparameter configuration across five real-world arboretum, forest, and historic stone benchmarks, \method{} achieves state-of-the-art LiDAR-only accuracy, scales smoothly from sub-$10\,\si{\mega\byte}$ rapid maps (\method{}-Fast) to high-definition colored maps, and supports millisecond, bit-exact $\SE{3}$ loop closure without retraining.

Several limitations point to concrete directions for future work.
First, keyframe spawning distance ($18\,\si{\meter}$), local submap bounds ($\pm 28\,\si{\meter}$), and active-band radius ($r_{\text{band}} = 0.50\,\si{\meter}$) are currently fixed at outdoor mobile-robotics and driving scales; confined indoor rooms and close-range physical manipulation tasks will require smaller or geometry-adaptive submap partitioning and finer band thresholds.
Second, \method{} currently operates as a mapping backend given external trajectory poses; differentiating through the local return CDF with respect to sensor pose $\T{W}{S} \in \SE{3}$ for direct scan-to-map odometry---paired with active-window submap routing and a small Voronoi boundary halo so shifted bisectors remain fully supervised after large loop closures---would yield a tightly coupled SLAM system.
Finally, because the non-carving UDF conservatively retains all observed hit envelopes, transient movers leave persistent active bands unless filtered; extending the hazard field with temporal ephemerality, view-dependent specular reflections, and direct $O(1)$ extinction queries $\sigma(\vect{x})$ for risk-aware traversability and motion planning are promising avenues for long-term autonomy.

%% file: sections/appendix.tex
\section{Additional Implementation Details}
\label{sec:appendix}

\paragraph{Unified Ray-Casting Evaluation Protocol.}
All methods are queried along identical held-out LiDAR rays using Open3D Embree ray--mesh intersection for mesh-based baselines, DDA ray-casting for OctoMap, and native rendering for neural and Gaussian-splatting methods. While 3D point-cloud metrics (C-$\ell_1$, Comp, Acc, F@10, F@20) are computed against the full raw held-out 3D point clouds for all methods, range-image Gaussian-splatting baselines (Splat-LOAM~\cite{giacomini2025splatloam} and GS-LiDAR~\cite{jiang2025gslidar}) compute ray-level range metrics ($\text{p50}$, $\text{W1}$) on their projected spherical range-image pixels (e.g., $32\times 1000$ on Evo vs.\ $67.5\text{k}$ raw hit rays/pose), which overwrites colliding behind-canopy returns and slightly flatters their $\text{W1}$ on dense high-ray-count forests compared to ray-based methods evaluated on all raw 3D rays. Similarly, on mixed canopy-and-wall scenes (such as \texttt{new-college-03}), continuous $\text{W1} = \int_0^{s_{\max}} \abs{C(s) - u(s - r^*)}\,ds$ naturally assigns higher integrated tail area to calibrated multi-return CDFs than to deterministic single-surface meshes ($\abs{\hat{r} - r^*}$): when a ray partially transmits through foreground foliage (e.g., $C(s)$ steps to $0.4$ at $5\,\si{\meter}$ and $1.0$ at a $25\,\si{\meter}$ background wall), any single held-out return at $5\,\si{\meter}$ integrates the remaining $0.6 \times 20\,\si{\meter}$ background probability mass across the intervening gap, whereas strictly proper quadratic scoring (CRPS / Root-CRPS~\cite{gneiting2007strictly}) rewards calibrated bimodal return uncertainty without collapsing onto a single mode.

\paragraph{Coarse-to-Fine Schedule and 3D Regularization.}
To lock in smooth macro-geometry before fine hash levels activate, only the $4$ coarsest hash levels are active at step $0$, and the remaining $8$ finer levels unlock linearly over the first $15\%$ of training steps.
The regularization term $\mathcal{L}_{\text{reg}} = \lambda_{\text{curv}}\mathcal{L}_{\text{curv}} + \lambda_{\text{hash}}\mathcal{L}_{\text{hash}}$ in \cref{eq:composite_loss} is evaluated lazily every $8$ steps ($16$ for \method{}-Fast, with matching weight rescaling for $<1\%$ runtime overhead):
$\mathcal{L}_{\text{curv}} = \sqrt{\frac{1}{N_c}\sum_{n=1}^{N_c}(\Delta^2 f_n)^2 + \varepsilon}$ ($\lambda_{\text{curv}} = 0.008$) is an RMS second-order finite-difference 3D Laplacian penalty with $\Delta^2 f_n = f(\vect{x}_n + \delta\hat{\vect{u}}_n) - 2f(\vect{x}_n) + f(\vect{x}_n - \delta\hat{\vect{u}}_n)$ evaluated on local unit-length opacity $f(\vect{x}) = 1 - e^{-\sigma(\vect{x})}$ across $N_c = 2{,}048$ random 3D points per batch ($75\%$ jittered near observed hits, $25\%$ along free-space ray interiors) along random unit directions $\hat{\vect{u}}_n$, with step size $\delta$ annealed from $0.12\,\si{\meter}$ to $0.03\,\si{\meter}$ across the warmup; and $\mathcal{L}_{\text{hash}}$ ($\lambda_{\text{hash}} = 0.002$) applies $\ell_2$ weight decay strictly to fine hash levels (weight $0$ for levels $l \le 4$, ramping linearly to $1$ at $l = 12$).

\paragraph{Mixed-Precision Training and Master Weights.}
During training, per-keyframe hash tables are maintained as \texttt{float32} master weights (evaluated under \texttt{bfloat16} mixed precision with \texttt{torch.compile}) alongside \texttt{float16} UDF grids. While post-training 8-bit quantization (per-keyframe affine \texttt{uint8} hash tables and square-root \texttt{uint8} UDF grids over $[0, 32\,\si{\meter}]$) preserves accuracy for forward rendering (\cref{sec:app_quantization}), floating-point master weights are retained during optimization so small gradient updates do not underflow quantization bins.

\paragraph{Causal Online Streaming Replay.}
In causal online streaming mode, only the lightweight shared ray-drop head (and optional color MLP, \cref{sec:app_color}) receives global updates across keyframes, which we stabilize against temporal drift via a $50/50$ experience replay buffer mixing incoming and previously seen rays.

\input{sections/appendix_benchmarks}

\section{Ablations}
\label{sec:ablations}

\subsection{Hash Table Size and Map Compactness}
\label{sec:app_hash_ablation}

Because hard UDF density gating restricts active hash lookups to a thin $r_{\text{band}} = 0.50\,\si{\meter}$ shell around observed surfaces ($0.65\%$ voxel occupancy on Bodleian~02; $2.24\%$ on Evo Finland), hash collisions occurring in empty space cannot corrupt the predicted extinction field. To quantify how aggressively per-keyframe hash tables can be compressed across all three operating tiers, we sweep $\log_2 T$ (post-training 8-bit quantized) for \textbf{\method{}-HD} (8~epochs, $112^3$ routed UDF; $\log_2 T \in \{8,\dots,17\}$ on Bodleian~02 and $\{9,\dots,16\}$ on Evo), \textbf{\method{}-Standard} (5~epochs, $64^3$ UDF; $\log_2 T \in \{8,\dots,16\}$ / $\{9,\dots,16\}$), and \textbf{\method{}-Fast} (2~epochs, $48^3$ UDF, batch size $16{,}384$; $\log_2 T \in \{8,\dots,16\}$ / $\{9,\dots,16\}$) on our largest map (\texttt{bodleian-library-02}, $M=30$ keyframes, $89.4\,\si{\mega\byte}$ in \method{}-HD) and our densest 3D volumetric forest (\texttt{evo}, $M=21$ keyframes, $62.6\,\si{\mega\byte}$ in \method{}-HD), supplemented by compact UDF cross-checks ($80^3, 48^3, 32^3$) to trace the full memory--accuracy Pareto frontier ($62$ runs total).

\begin{figure*}[t]
  \centering
  \includegraphics[width=\textwidth]{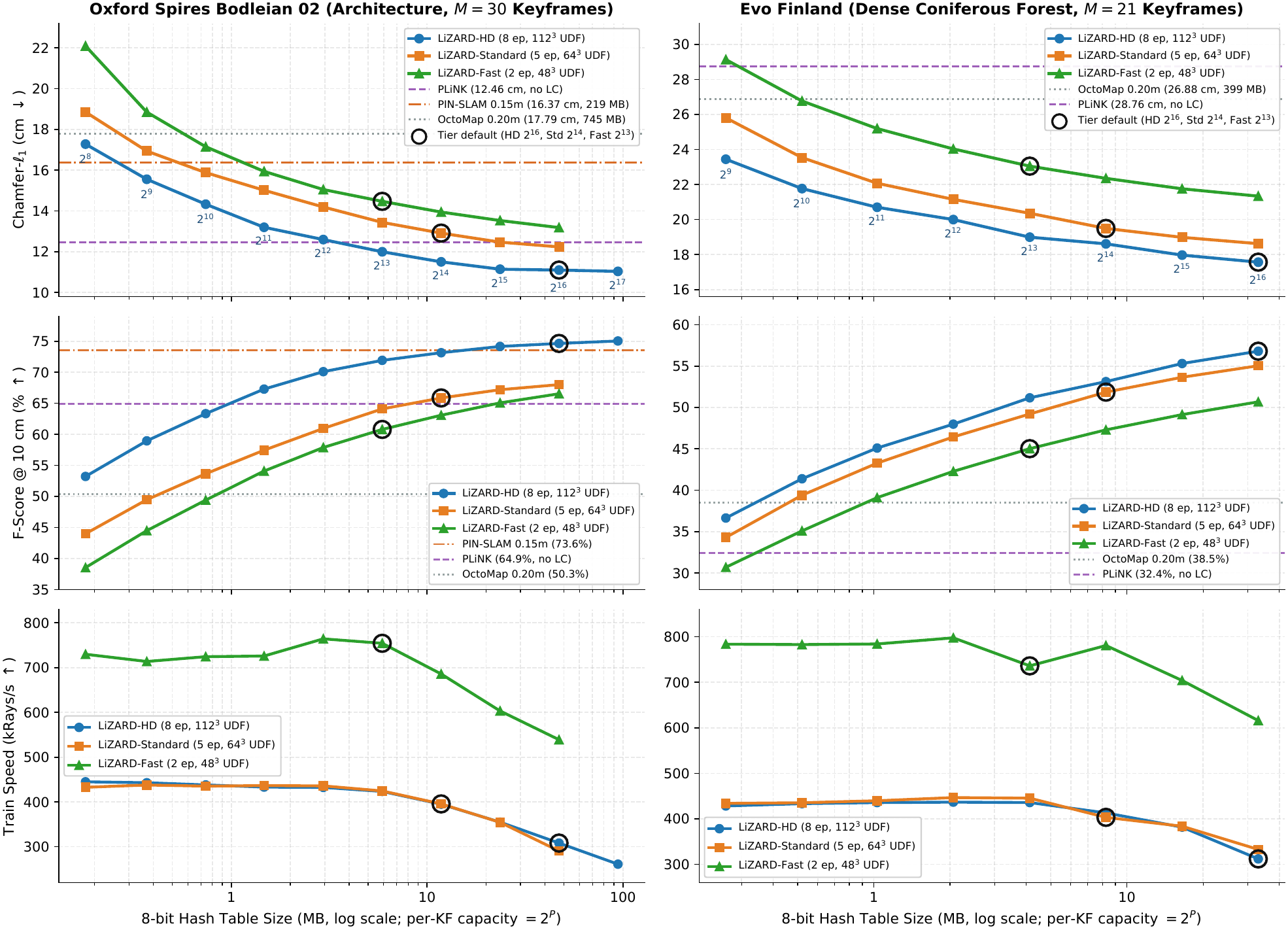}
  \caption{\textbf{Hash table size ablation across all three \method{} tiers} (\method{}-HD: 8~ep / $112^3$ UDF; \method{}-Standard: 5~ep / $64^3$ UDF; \method{}-Fast: 2~ep / $48^3$ UDF; all 8-bit quantized) on Oxford Spires \texttt{bodleian-library-02} (left, $M=30$ keyframes) and Evo Finland (right, $M=21$ keyframes). Black rings highlight each tier's default operating point ($2^{16}$, $2^{14}$, $2^{13}$). \emph{Top:} Held-out 3-sample Chamfer-$\ell_1$ versus total 8-bit hash size (log scale; per-keyframe size $2^P$). \emph{Middle:} F@10\,cm. \emph{Bottom:} Training throughput (kRays/s). Diminishing returns set in above $2^{15}$, while $2^{13}$--$2^{12}$ tables saturate GPU L2 cache ($+30$--$50\%$ throughput across all three tiers) at modest C-$\ell_1$ cost.}
  \label{fig:app_hash_ablation}
\end{figure*}

\begin{figure*}[t]
  \centering
  \includegraphics[width=\textwidth]{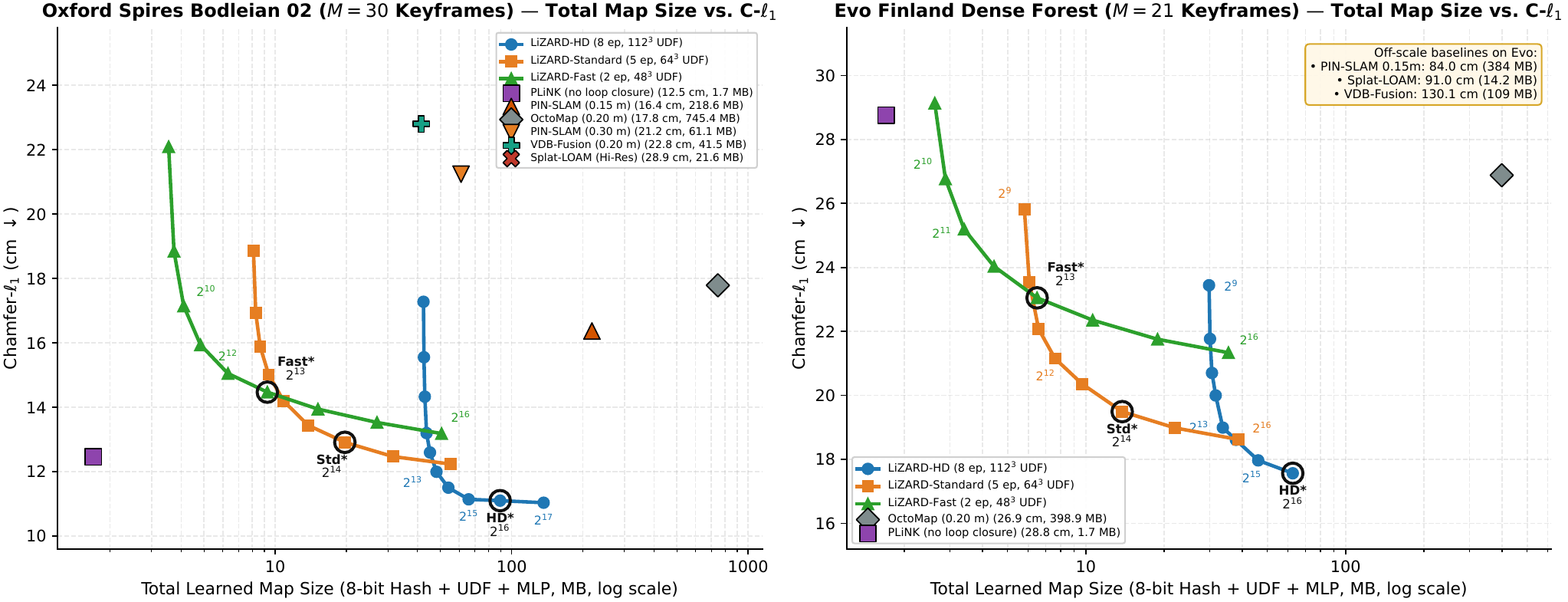}
  \caption{\textbf{Total 8-bit learned map size (Hash + Routed UDF + MLP) versus Chamfer-$\ell_1$ Pareto frontier} across \method{}-HD, \method{}-Standard, and \method{}-Fast on Bodleian~02 (left) and Evo Finland (right), compared against competing SOTA baselines. Black rings mark the three default tiers. Jointly reducing hash capacity and UDF resolution reaches $2.8$--$9.3\,\si{\mega\byte}$ loop-closable maps while still outperforming PIN-SLAM, OctoMap, VDB-Fusion, and Splat-LOAM.}
  \label{fig:app_total_size_pareto}
\end{figure*}

\Cref{fig:app_hash_ablation} shows that hash capacity exhibits strong diminishing returns above $2^{15}$ across all three tiers: halving the \method{}-HD hash table ($2^{16}\!\to\!2^{15}$) costs only $+0.04\,\si{\centi\meter}$ C-$\ell_1$ on Bodleian~02 ($11.10\!\to\!11.14\,\si{\centi\meter}$) and $+0.40\,\si{\centi\meter}$ on Evo ($17.57\!\to\!17.97\,\si{\centi\meter}$), while doubling to $2^{17}$ ($94.4\,\si{\mega\byte}$ hash) improves Bodleian~02 by just $0.06\,\si{\centi\meter}$ at an $18\%$ training-time penalty. Across all three tiers, shrinking per-keyframe tables from $2^{16}$ to $2^{13}$--$2^{12}$ boosts training throughput by $30$--$50\%$ as tables become GPU L2-cache resident (reaching $433$--$447\,\text{kRays/s}$ for HD/Standard and $764$--$798\,\text{kRays/s}$ for Fast). On Bodleian~02, \method{}-HD at $2^{13}$ ($8\times$ smaller hash, $5.90\,\si{\mega\byte}$) achieves $12.00\,\si{\centi\meter}$ C-$\ell_1$ (still beating PLiNK at $12.46\,\si{\centi\meter}$), and even under extreme compression degrades gracefully: \method{}-HD with a $128\times$ smaller hash ($2^{9}$, $0.37\,\si{\mega\byte}$) achieves $15.55\,\si{\centi\meter}$ (beating PIN-SLAM $0.15\,\si{\meter}$ at $16.37\,\si{\centi\meter}$ / $218.6\,\si{\mega\byte}$) and a $256\times$ smaller hash ($2^{8}$, $0.18\,\si{\mega\byte}$) reaches $17.28\,\si{\centi\meter}$ (beating OctoMap at $17.79\,\si{\centi\meter}$ / $745.4\,\si{\mega\byte}$). On Evo, \method{}-HD at $2^{9}$ ($0.26\,\si{\mega\byte}$ hash) achieves $23.44\,\si{\centi\meter}$, \method{}-Standard at $2^{9}$ ($5.80\,\si{\mega\byte}$ total) achieves $25.81\,\si{\centi\meter}$, and \method{}-Fast at $2^{10}$ ($2.88\,\si{\mega\byte}$ total, $2.4\,\si{\minute}$ training) achieves $26.77\,\si{\centi\meter}$---all outperforming every competing baseline (OctoMap $26.88\,\si{\centi\meter}$, PLiNK $28.76\,\si{\centi\meter}$, PIN-SLAM $83.97\,\si{\centi\meter}$).

As \Cref{fig:app_total_size_pareto} illustrates, once hash size drops below $2^{15}$, the dense $112^3$ routed UDF ($42.15\,\si{\mega\byte}$ on Bodleian~02; $29.50\,\si{\mega\byte}$ on Evo) becomes the dominant storage term, whereas the three \method{} tiers cleanly partition the accuracy--size--speed frontier. Jointly compacting the UDF to $48^3$ or $32^3$ yields sub-$10\,\si{\mega\byte}$ and sub-$5\,\si{\mega\byte}$ loop-closable maps that remain highly accurate: on Bodleian~02, 5-epoch $(2^{13}, 48^3)$ occupies $9.26\,\si{\mega\byte}$ total at $12.37\,\si{\centi\meter}$ C-$\ell_1$ ($70.10\%$ F@10, beating PLiNK with $+5.2\%$ higher F@10), 2-epoch \method{}-Fast at $(2^{11}, 48^3)$ occupies $4.83\,\si{\mega\byte}$ ($40\,\si{\second}$ training) at $15.94\,\si{\centi\meter}$ (beating PIN-SLAM $0.15\,\si{\meter}$), and 5-epoch $(2^{12}, 32^3)$ occupies $3.97\,\si{\mega\byte}$ at $15.80\,\si{\centi\meter}$ ($55\times$ smaller than PIN-SLAM $0.15\,\si{\meter}$). On Evo, 5-epoch $(2^{12}, 48^3)$ occupies $4.43\,\si{\mega\byte}$ at $21.90\,\si{\centi\meter}$, while 2-epoch \method{}-Fast at $(2^{12}, 32^3)$ occupies just $2.79\,\si{\mega\byte}$ ($2.4\,\si{\minute}$ training, $802\,\text{kRays/s}$) at $26.19\,\si{\centi\meter}$ ($137\times$ smaller than PIN-SLAM $0.15\,\si{\meter}$ while beating every competing baseline). Because $>97\%$ of routed UDF voxels lie in empty space outside $r_{\text{band}}$, sparse or entropy-coded UDF storage on disk is a straightforward avenue to retain full $112^3$ fidelity at a fraction of the file size.

On the Bodleian~02 Pareto plot (\Cref{fig:app_total_size_pareto}, left), PLiNK's $1.7\,\si{\mega\byte}$ monolithic MLP appears highly compact in pure map size versus C-$\ell_1$ ($12.46\,\si{\centi\meter}$). This reflects scene compressibility rather than map scale: despite the large spatial extent of predominantly piecewise-planar architectural benchmarks (Bodleian~02 and New College~03, $M=29$--$30$), their low active surface density ($0.65\%$ voxel occupancy on Bodleian~02) and smooth macro-geometry allow a global MLP to remain competitive in coarse C-$\ell_1$---though it already loses $8$--$10\%$ F@10 on fine $<10\,\si{\centi\meter}$ detail ($64.88\%$ vs.\ $74.67\%$ on Bodleian~02; $63.05\%$ vs.\ $71.29\%$ on New College~03), and achieves that $1.7\,\si{\mega\byte}$ footprint at the cost of no loop closure, $19.1\,\si{\minute}$ training, and $5$--$7\times$ slower rendering. In contrast, once high-frequency volumetric foliage is introduced (Evo Finland at $2.24\%$ occupancy and Wytham Woods, despite smaller $M=21$--$23$ footprints), PLiNK's fixed global capacity saturates ($28.76$--$33.67\,\si{\centi\meter}$ C-$\ell_1$, $32.4\%$ F@10), whereas compact \method{} configurations dominate the entire Pareto frontier.

\subsection{Post-Training 8-Bit Quantization}
\label{sec:app_quantization}

\Cref{tab:app_quantization} compares \texttt{fp16} and post-training 8-bit quantized maps (per-keyframe affine \texttt{uint8} hash tables plus square-root-encoded \texttt{uint8} UDF grids, \cref{subsec:features_decoding}) for \method{}-HD across all five benchmarks. Quantization reduces total map memory by a uniform $2.0\times$ while incurring only $+0.04$--$0.18\,\si{\centi\meter}$ C-$\ell_1$ on architectural, mixed, and deciduous scenes ($+0.46\,\si{\centi\meter}$ on dense coniferous forest in Evo), preserving F@10 within $0.09$--$1.04\%$. This near-lossless compression is enabled by the low-Lipschitz, weight-decayed frozen density decoder, which prevents small hash-feature quantization perturbations from amplifying into spurious extinction spikes.

\begin{table}[t]
  \centering
  \caption{Post-training 8-bit quantization versus \texttt{fp16} for \method{}-HD across all five benchmarks (3-sample C-$\ell_1$ in $\si{\centi\meter}\!\downarrow$, F@10 in $\%\!\uparrow$, and total map size in $\si{\mega\byte}$). Paired \texttt{fp16} and 8-bit numbers are evaluated on the same checkpoint and random seed (within $\le 0.05\,\si{\centi\meter}$ Monte Carlo variance of Tables~\ref{tab:bench_forests}--\ref{tab:bench_architecture}).}
  \label{tab:app_quantization}
  \scriptsize
  \setlength{\tabcolsep}{3.0pt}
  \begin{tabular}{@{}l rr rr r@{}}
    \toprule
    & \multicolumn{2}{c}{\texttt{fp16}} & \multicolumn{2}{c}{8-bit Quantized} & \\
    \cmidrule(lr){2-3} \cmidrule(lr){4-5}
    Dataset & MB & C-$\ell_1$ / F@10 & MB & C-$\ell_1$ / F@10 & $\Delta$C-$\ell_1$ \\
    \midrule
    BotanicGarden  & 29.8  & 11.96 / 69.87 & 14.9 & 12.14 / 69.27 & $+0.18$ \\
    Wytham Woods   & 137.0 & 19.71 / 54.02 & 68.5 & 19.79 / 53.86 & $+0.08$ \\
    Evo Finland    & 125.1 & 17.11 / 57.84 & 62.6 & 17.57 / 56.79 & $+0.46$ \\
    Bodleian~02    & 178.7 & 11.06 / 74.73 & 89.4 & 11.10 / 74.64 & $+0.04$ \\
    New College~03 & 172.8 & 12.09 / 71.48 & 86.4 & 12.14 / 71.32 & $+0.05$ \\
    \bottomrule
  \end{tabular}
\end{table}

\subsection{Hard UDF Density Gating}
\label{sec:app_udf_gating}

\Cref{tab:app_udf_gating} evaluates hard UDF density gating ($\sigma(\vect{x}) = 0$ wherever $d(\vect{x}) > r_{\text{band}}$) on Oxford Spires \texttt{new-college-03} (5 epochs, $2^{16}$ hash tables, $112^3$ routed UDF). Without hard gating, empty-space hash collisions produce mid-air floaters that degrade Accuracy ($20.81\,\si{\centi\meter}$) and force $25\%$ of ray knots to be spent on free-space carving. Enabling hard UDF gating eliminates empty-space floaters directly---improving Accuracy by $-6.28\,\si{\centi\meter}$ ($20.81\!\to\!14.53\,\si{\centi\meter}$) and overall C-$\ell_1$ by $-1.04\,\si{\centi\meter}$ ($14.84\!\to\!13.80\,\si{\centi\meter}$, $+1.53\%$ F@10)---while allowing $95\%$ of knots to be concentrated inside active surface bands.

\begin{table}[t]
  \centering
  \caption{Hard UDF density gating ablation on Oxford Spires \texttt{new-college-03} (5 epochs, $2^{16}$ hash tables, $112^3$ UDF, $r_{\text{band}} = 0.50\,\si{\meter}$). Enabling hard gating eliminates empty-space hash-collision floaters (sharply improving Acc) and frees carving knots for active bands.}
  \label{tab:app_udf_gating}
  \scriptsize
  \setlength{\tabcolsep}{2.2pt}
  \begin{tabular}{@{}l rrrrrr@{}}
    \toprule
    Configuration & C-$\ell_1$ $\downarrow$ & Comp $\downarrow$ & Acc $\downarrow$ & F@10 $\uparrow$ & F@20 $\uparrow$ & p50 $\downarrow$ \\
    \midrule
    No UDF gate ($75\%$ active)     & 14.84 & \textbf{8.87} & 20.81 & 69.08 & 84.40 & 5.09 \\
    Hard UDF gate ($95\%$ active)   & \textbf{13.80} & 13.07 & \textbf{14.53} & \textbf{70.61} & \textbf{85.56} & \textbf{4.52} \\
    \bottomrule
  \end{tabular}
\end{table}

\subsection{Frozen Zero-Shot Density Decoder}
\label{sec:app_frozen_decoder}

\Cref{tab:app_frozen_decoder} ablates freezing the shared density decoder versus joint from-scratch training and cross-domain transfer ($2^{15}$ hash tables, $112^3$ UDF, 4 epochs, trainable ray-drop head). On \texttt{new-college-03}, a frozen weight-decayed decoder matches joint from-scratch training ($16.60$ vs.\ $16.56\,\si{\centi\meter}$ C-$\ell_1$, $69.84\%$ vs.\ $69.85\%$ F@10), and a strictly disjoint forest-pretrained decoder (\texttt{wytham\_wd}) transfers zero-shot to Gothic stone architecture within $+0.33\,\si{\centi\meter}$ ($16.89\,\si{\centi\meter}$). On Wytham Woods, controlling the decoder's hidden-layer weight norm via decoupled \texttt{AdamW} weight decay ($\norm{\vect{W}}_F$: $69.84\!\to\!17.45$) improves zero-shot transfer from NC03 by $-1.63\,\si{\centi\meter}$ C-$\ell_1$ and $+3.82\%$ F@10 ($25.12\!\to\!23.49\,\si{\centi\meter}$), confirming that low-Lipschitz weight conditioning---rather than domain matching---governs cross-environment generalization.

\begin{table}[t]
  \centering
  \caption{Frozen zero-shot density decoder ablation ($2^{15}$ hash tables, $112^3$ UDF, 4 epochs, trainable ray-drop head). Top: frozen vs.\ joint training and cross-domain transfer on \texttt{new-college-03}. Bottom: effect of decoder weight-norm conditioning ($\norm{\vect{W}}_F$) on zero-shot transfer to Wytham Woods.}
  \label{tab:app_frozen_decoder}
  \scriptsize
  \setlength{\tabcolsep}{2.4pt}
  \begin{tabular}{@{}l r rrrr@{}}
    \toprule
    Decoder Configuration & $\norm{\vect{W}}_F$ & C-$\ell_1$ $\downarrow$ & F@10 $\uparrow$ & F@20 $\uparrow$ & p50 $\downarrow$ \\
    \midrule
    \multicolumn{6}{@{}l}{\textit{Target: Oxford Spires \texttt{new-college-03} (Architecture + Parkland)}} \\
    Joint from scratch               & ---   & \textbf{16.56} & \textbf{69.85} & \textbf{84.24} & 4.98 \\
    Frozen \texttt{nc03\_wd} (in-domain) & 17.45 & 16.60 & 69.84 & 84.18 & \textbf{4.90} \\
    Frozen \texttt{wytham\_wd} (forest)  & 4.45  & 16.89 & 68.80 & 83.75 & 4.97 \\
    Frozen synthetic forest          & 7.67  & 17.04 & 67.36 & 83.26 & 5.11 \\
    \midrule
    \multicolumn{6}{@{}l}{\textit{Target: Wytham Woods (Dense Deciduous Forest, Zero-Shot)}} \\
    Frozen NC03 (unregularized)      & 69.84 & 25.12 & 45.15 & 67.32 & 27.03 \\
    Frozen synthetic forest          & 7.67  & 23.78 & 46.47 & 69.58 & 23.71 \\
    Frozen \texttt{nc03\_wd} (AdamW) & 17.45 & \textbf{23.49} & \textbf{48.97} & \textbf{70.27} & \textbf{22.56} \\
    \bottomrule
  \end{tabular}
\end{table}

\subsection{3D RGB Color Channel Extension}
\label{sec:app_color}

To test whether \method{} can jointly learn a photorealistic 3D appearance field without sacrificing geometric accuracy, map compactness, 8-bit quantizability, or zero-retrain SE(3) loop closure, we attach a lightweight SE(3)-invariant 3D color head $c(\vect{x}) \in [0, 1]^3$ (2-layer 64-wide MLP, $\approx 11\,\si{\kilo\byte}$ in \texttt{fp16}) supervised via Smooth-$\ell_1$ ($\beta = 0.05$) RGB loss at observed LiDAR hit points $\vect{p}^* = \vect{o} + r^*\vect{d}$. Ground-truth per-ray RGB targets are projected directly onto raw fisheye/pinhole camera frames on Oxford Spires \texttt{new-college-03} (3$\times$ Alphasense fisheye cameras; $76.9\%$ of hits colored) and BotanicGarden \texttt{1018\_00} (stereo Dalsa RGB + 100\,Hz camera-timestamp pose interpolation; $23.9\%$ of hits colored), using a $3\times 3$-dilated pixel-space Z-buffer to reject camera--LiDAR parallax occlusions. All models use the exact same zero-leakage 80/20 pose holdout split and frozen zero-shot density decoders (\cref{sec:exp_implementation}).

We compare three color-head couplings on \method{}-Standard (\texttt{new-college-03}, 5~epochs, 8-bit quantized) in \Cref{tab:app_color}:
(i)~\texttt{shared\_detached}, which reads detached geometry hash features (zero geometric coupling, $0\,\si{\mega\byte}$ hash overhead);
(ii)~\texttt{shared\_joint}, which backpropagates $\lambda_{\text{color}}\mathcal{L}_{\text{RGB}}$ into the shared geometry hash grid ($0\,\si{\mega\byte}$ overhead); and
(iii)~\texttt{aux\_hash}, which pairs detached geometry features with a compact dedicated keyframe-routed color hash ($L{=}8$ levels, $F{=}2$, $2^{12}$ entries/KF, quantized to per-KF affine \texttt{uint8}, sharing the exact keyframe SE(3) poses for bit-exact loop closure).

Detached geometry features alone underperform on RGB ($14.55\,\si{\decibel}$ PSNR) because a density-only hash collapses flat-surface texture. Joint supervision (\texttt{shared\_joint}) boosts PSNR to $16.19$--$16.28\,\si{\decibel}$ at zero memory overhead, but introduces mild geometric contention against the frozen density decoder ($+0.07$ to $+0.33\,\si{\centi\meter}$ C-$\ell_1$ as $\lambda_{\text{color}}$ increases from $0.20$ to $1.00$). In contrast, \texttt{aux\_hash} achieves \textbf{zero geometric degradation by construction} while simultaneously delivering the highest held-out RGB fidelity: capping its finest color resolution at $1024$ ($\approx 5.5\,\si{\centi\meter}$ voxels) with fine-level $\ell_2$ decay ($0.005$) suppresses single-frame auto-exposure overfitting and reaches $16.39\,\si{\decibel}$ GT-point / $15.93\,\si{\decibel}$ predicted-point PSNR on \texttt{new-college-03} ($+1.90\,\si{\mega\byte}$) and $16.77\,\si{\decibel}$ / $16.01\,\si{\decibel}$ on BotanicGarden ($+0.33\,\si{\mega\byte}$).

\begin{figure*}[t]
  \centering
  \includegraphics[width=\textwidth]{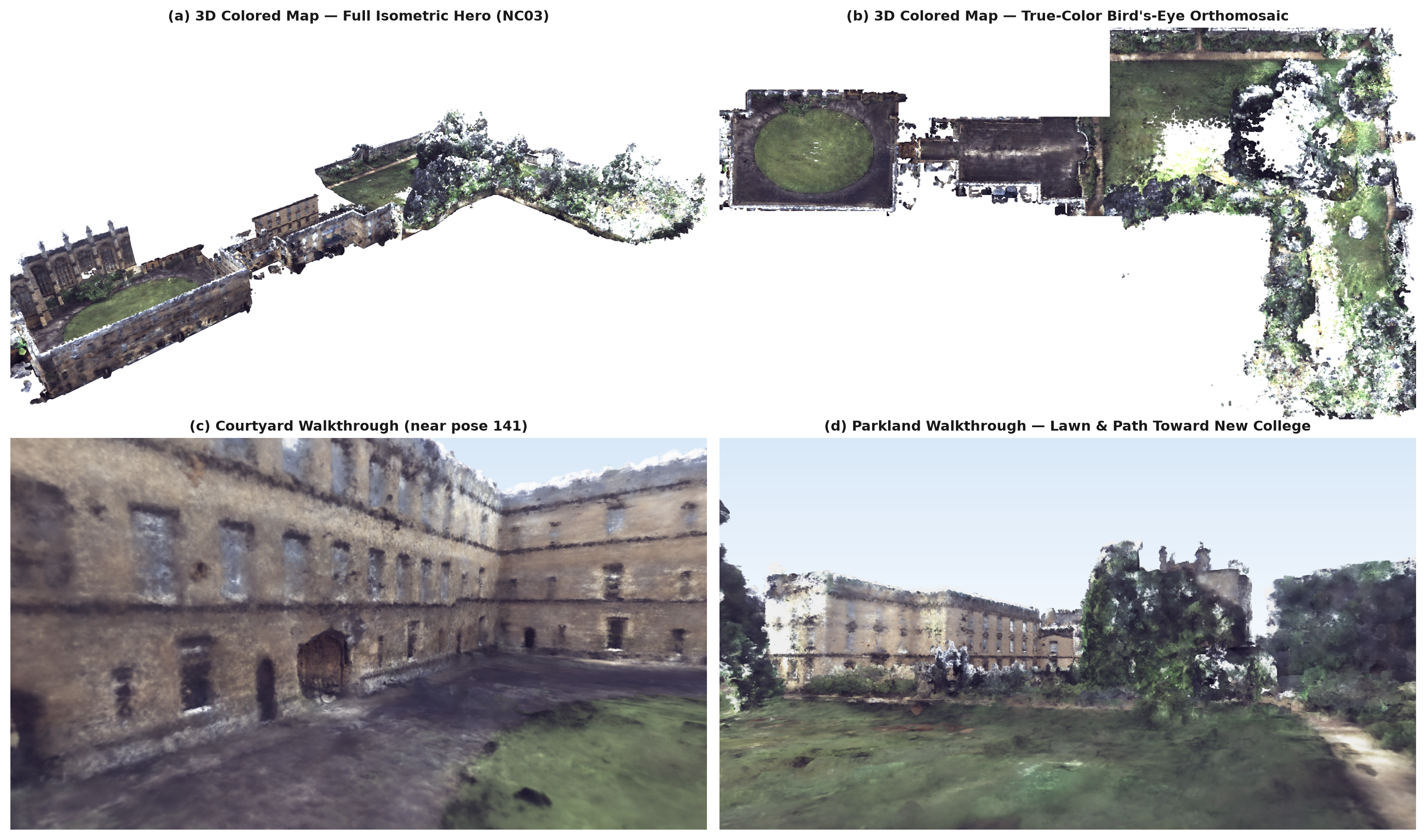}
  \caption{\textbf{Dense 3D colored map of Oxford Spires \texttt{new-college-03}} synthesized from the 8-bit \method{}-HD Color model ($88.3\,\si{\mega\byte}$, \texttt{aux\_hash} $L{=}8, 2^{12}$/KF, $r_{\max}{=}1024$): (a)~full isometric overview, (b)~true-color bird's-eye orthomosaic, (c)~courtyard walkthrough near pose~141, and (d)~parkland walkthrough looking toward New College.}
  \label{fig:app_color_courtyard}
\end{figure*}

Scaling \texttt{aux\_hash} to \method{}-HD (8~epochs, 8-bit quantized; bottom of \Cref{tab:app_color}) preserves all baseline geometric metrics ($12.12$ vs.\ $12.14\,\si{\centi\meter}$ C-$\ell_1$ on \texttt{new-college-03}; $12.21$ vs.\ $12.14\,\si{\centi\meter}$ on BotanicGarden) at just $+2.2\%$ total map size ($88.31\,\si{\mega\byte}$ and $15.27\,\si{\mega\byte}$), adds only $+4.2\,\si{\milli\second}$ per 35k-point scan, incurs $0.00$--$0.01\,\si{\decibel}$ 8-bit quantization loss, and maintains bit-exact zero-retrain SE(3) loop closure for both geometry and color ($7.67\,\si{\milli\second}$ on NC03: PSNR $16.13 \to 13.07 \to 16.13\,\si{\decibel}$; $1.44\,\si{\milli\second}$ on BotanicGarden: $16.91 \to 13.40 \to 16.91\,\si{\decibel}$). \Cref{fig:app_color_courtyard} visualizes the resulting dense 3D colored map synthesized directly from the learned volumetric CDF and 3D RGB head.

\begin{table*}[t]
  \centering
  \caption{\textbf{3D RGB color channel ablation and \method{}-HD scaling} (strict 20\% held-out novel poses, post-training 8-bit quantized). RGB PSNR ($\si{\decibel}\!\uparrow$) and MAE ($\text{/}255\!\downarrow$) are evaluated at both held-out GT hit points $\vect{p}^*$ and end-to-end predicted \method{} median hit points $\hat{\vect{p}}$. \texttt{aux\_hash} ($L{=}8$, $2^{12}$/KF, $r_{\max}{=}1024$) achieves zero geometric degradation and the highest RGB fidelity for only $+2.2\%$ map size in \method{}-HD.}
  \label{tab:app_color}
  \scriptsize
  \setlength{\tabcolsep}{3.6pt}
  \begin{tabular}{@{}l r rrr rr rr@{}}
    \toprule
    & 8-bit & \multicolumn{3}{c}{3D Geometry (3-sample)} & \multicolumn{2}{c}{RGB @ GT $\vect{p}^*$} & \multicolumn{2}{c}{RGB @ Pred $\hat{\vect{p}}$} \\
    \cmidrule(lr){3-5} \cmidrule(lr){6-7} \cmidrule(lr){8-9}
    Configuration & MB & C-$\ell_1$ $\downarrow$ & F@10 $\uparrow$ & p50 $\downarrow$ & PSNR $\uparrow$ & MAE $\downarrow$ & PSNR $\uparrow$ & MAE $\downarrow$ \\
    \midrule
    \multicolumn{9}{@{}l}{\textit{Oxford Spires \texttt{new-college-03} — \method{}-Standard (5~ep, $2^{14}$ geo hash, $64^3$ UDF, 129 held-out poses)}} \\
    \method{}-Standard (no color)                & 19.10 & 14.44 & 66.06 & 5.97 & ---   & ---   & ---   & ---   \\
    \texttt{shared\_detached}                    & 19.06 & \textbf{14.45} & \textbf{66.05} & 5.97 & 14.55 & 31.78 & 14.53 & 31.80 \\
    \texttt{shared\_joint} ($\lambda{=}0.20$)    & 19.06 & 14.51 & 65.85 & 6.04 & 16.19 & 24.64 & 15.60 & 26.29 \\
    \texttt{shared\_joint} ($\lambda{=}0.50$)    & 19.06 & 14.64 & 65.43 & 6.15 & 16.26 & 24.38 & 15.62 & 26.24 \\
    \texttt{shared\_joint} ($\lambda{=}1.00$)    & 19.06 & 14.77 & 64.98 & 6.31 & 16.28 & 24.22 & 15.77 & 25.74 \\
    \texttt{aux\_hash} ($L{=}8, 2^{12}, r{=}2560$) & 20.96 & 14.46 & 66.03 & \textbf{5.96} & 16.31 & 23.95 & 15.90 & 25.16 \\
    \texttt{aux\_hash} ($L{=}10, 2^{13}, r{=}2560$) & 23.81 & 14.47 & \textbf{66.05} & 5.97 & 16.25 & 24.11 & 15.79 & 25.48 \\
    \textbf{\texttt{aux\_hash} ($L{=}8, 2^{12}, r{=}1024$)} & 20.96 & 14.48 & 65.99 & 5.97 & \textbf{16.39} & \textbf{23.70} & \textbf{15.93} & \textbf{25.04} \\
    \midrule
    \multicolumn{9}{@{}l}{\textit{BotanicGarden \texttt{1018\_00} — \method{}-Standard (5~ep, $2^{14}$ geo hash, $64^3$ UDF, 77 held-out poses)}} \\
    \method{}-Standard (no color)                & 3.30  & 13.25 & 65.72 & 13.22 & ---   & ---   & ---   & ---   \\
    \texttt{shared\_joint} ($\lambda{=}0.20$)    & 3.33  & 13.35 & 65.52 & 13.36 & 16.17 & 24.80 & 15.53 & 26.77 \\
    \textbf{\texttt{aux\_hash} ($L{=}8, 2^{12}, r{=}1024$)} & 3.66 & \textbf{13.28} & \textbf{65.69} & \textbf{13.27} & \textbf{16.77} & \textbf{22.66} & \textbf{16.01} & \textbf{24.89} \\
    \midrule
    \multicolumn{9}{@{}l}{\textit{Scaled \method{}-HD Color (8~ep, $2^{16}$ geo hash, $112^3$ UDF, \texttt{aux\_hash} $L{=}8, 2^{12}, r{=}1024$)}} \\
    NC03 \method{}-HD (no color)                 & 86.40 & 12.14 & 71.32 & 5.08  & ---   & ---   & ---   & ---   \\
    \textbf{NC03 \method{}-HD Color}             & 88.31 & \textbf{12.12} & \textbf{71.35} & \textbf{5.07} & \textbf{16.32} & \textbf{23.83} & \textbf{15.98} & \textbf{24.81} \\
    BotanicGarden \method{}-HD (no color)        & 14.90 & 12.14 & 69.27 & 11.28 & ---   & ---   & ---   & ---   \\
    \textbf{BotanicGarden \method{}-HD Color}    & 15.27 & 12.21 & \textbf{69.29} & \textbf{11.15} & \textbf{16.79} & \textbf{22.61} & \textbf{16.11} & \textbf{24.55} \\
    \bottomrule
  \end{tabular}
\end{table*}

%% file: sections/appendix_benchmarks.tex
\section{Full Per-Dataset Benchmark Tables}
\label{sec:app_full_benchmarks}

Tables~\ref{tab:bench_botanic_garden}--\ref{tab:bench_nc03} report the complete 11-column held-out novel-pose evaluation across all five benchmarks, including build times, Completion, Accuracy, F@20, median range error (p50), 1-Wasserstein range error (W1), deterministic 1-sample median sub-rows for probabilistic methods, and all baseline operating resolutions.

\begin{table*}[t]
  \centering
  \caption{Full held-out novel-pose evaluation on \textbf{BotanicGarden \texttt{1018\_00}}~\cite{liu2024botanicgarden} (dense arboretum and narrow trails, dual Velodyne VLP-16 + Livox Avia, 77 held-out poses). For each \method{} tier we report both 3-sample stochastic CDF rendering (PLiNK protocol) and deterministic 1-sample median rendering (indented sub-row). PINGS~\cite{pan2025pings} additionally uses synchronized stereo Dalsa RGB cameras.}
  \label{tab:bench_botanic_garden}
  \footnotesize
  \setlength{\tabcolsep}{3.5pt}
  \begin{tabular}{@{}l c r r r r r r r r r@{}}
    \toprule
    Method & Loop Cl. & Build & Map & C-$\ell_1$ $\downarrow$ & Comp $\downarrow$ & Acc $\downarrow$ & F@10 $\uparrow$ & F@20 $\uparrow$ & p50 $\downarrow$ & W1 $\downarrow$ \\
           &          &       & (MB) & (cm) & (cm) & (cm) & (\%) & (\%) & (cm) & (cm) \\
    \midrule
    \textbf{\method{}-HD} (8-bit, 3-sample)              & Yes & 2.6\,min & 14.9 & \textbf{12.18} & \textbf{9.23} & 15.14 & \textbf{69.31} & \textbf{86.49} & \textbf{11.19} & \textbf{157.8} \\
    \quad \textit{1-sample median}                       &     &          &      & 13.68 & 16.51 & \textbf{10.84} & 67.21 & 85.05 & & \\
    \textbf{\method{}-Standard} (8-bit, 3-sample)        & Yes & 1.5\,min & 3.3  & 13.30 & 10.05 & 16.56 & 65.66 & 84.36 & 13.27 & 164.7 \\
    \quad \textit{1-sample median}                       &     &          &      & 15.50 & 18.93 & 12.06 & 62.90 & 81.99 & & \\
    \textbf{\method{}-Fast} (2\,ep, 3-sample)            & Yes & 27.6\,s  & \textbf{1.6} & 15.91 & 12.14 & 19.68 & 58.40 & 79.35 & 18.64 & 184.3 \\
    \quad \textit{1-sample median}                       &     &          &      & 20.54 & 26.36 & 14.72 & 54.07 & 74.38 & & \\
    \midrule
    PLiNK (3-sample)~\cite{mcdermott2025plink}                      & No  & 19.2\,min & 1.7 & 15.38 & 9.27  & 21.48 & 59.25 & 79.16 & 16.55  & 178.5 \\
    \quad \textit{1-sample median}                                  &     &           &              & 19.08 & 23.23 & 14.94 & 55.01 & 75.07 &        &       \\
    OctoMap ($0.20\,\si{\meter}$, pruned)~\cite{hornung2013octomap} & No  & 2.5\,s    & 66.6  & 20.03 & 25.25 & 14.81 & 41.14 & 72.76 & 31.60  & 213.1 \\
    PIN-SLAM ($0.15\,\si{\meter}$ vox)~\cite{pan2024pinslam}        & Yes & 1.7\,min  & 108.2 & 37.57 & 53.99 & 21.14 & 50.46 & 67.16 & 22.93  & 308.8 \\
    PIN-SLAM ($0.30\,\si{\meter}$ vox)~\cite{pan2024pinslam}        & Yes & 1.4\,min  & 30.0  & 45.43 & 69.45 & 21.42 & 47.46 & 64.43 & 25.82  & 311.7 \\
    Splat-LOAM (Default, 45k GS)~\cite{giacomini2025splatloam}      & Yes & 2.7\,min  & 2.4   & 57.22 & 47.36 & 67.07 & 16.81 & 38.71 & 46.19  & 417.8 \\
    Splat-LOAM (Hi-Res, 96k GS)~\cite{giacomini2025splatloam}       & Yes & 5.0\,min  & 5.0   & 58.62 & 47.57 & 69.67 & 17.35 & 38.95 & 40.07  & 190.5 \\
    VDB-Fusion ($0.20\,\si{\meter}$)~\cite{vizzo2022vdbfusion}      & No  & \textbf{1.8\,s} & 16.2  & 117.17 & 169.21 & 65.13 & 23.82 & 32.41 & 358.71 & 640.4 \\
    GS-LiDAR (30k iters)~\cite{jiang2025gslidar}                    & No  & 43.9\,min & 769.4 & 236.21 & 378.94 & 93.48 & 2.79  & 7.44  & 254.60 & 2268.9 \\
    \midrule
    PINGS (LiDAR + Stereo RGB)~\cite{pan2025pings}                  & Yes & 122.1\,min & 204.0 & 71.80 & 96.34 & 47.26 & 37.29 & 50.11 & 115.73 & 513.6 \\
    \midrule
    \textit{Raw training scans (\texttt{fp32} XYZ)}                 & --- & ---        & \textit{176.9} & --- & --- & --- & --- & --- & --- & --- \\
    \bottomrule
  \end{tabular}
\end{table*}

\begin{table*}[t]
  \centering
  \caption{Full held-out novel-pose evaluation on \textbf{Wytham Woods}~\cite{oh2024forests} (Oxford Dense Forests, dense UK deciduous forest with steep hillside and heavy understory, Hesai QT-64, 125 held-out poses).}
  \label{tab:bench_wytham}
  \footnotesize
  \setlength{\tabcolsep}{3.5pt}
  \begin{tabular}{@{}l c r r r r r r r r r@{}}
    \toprule
    Method & Loop Cl. & Build & Map & C-$\ell_1$ $\downarrow$ & Comp $\downarrow$ & Acc $\downarrow$ & F@10 $\uparrow$ & F@20 $\uparrow$ & p50 $\downarrow$ & W1 $\downarrow$ \\
           &          &       & (MB) & (cm) & (cm) & (cm) & (\%) & (\%) & (cm) & (cm) \\
    \midrule
    \textbf{\method{}-HD} (8-bit, 3-sample)              & Yes & 5.8\,min & 68.5 & \textbf{19.78} & \textbf{17.59} & 21.97 & \textbf{53.96} & \textbf{75.01} & \textbf{18.51} & 356.4 \\
    \quad \textit{1-sample median}                       &     &          &      & 27.79 & 37.41 & \textbf{18.17} & 49.45 & 70.07 & & \\
    \textbf{\method{}-Standard} (8-bit, 3-sample)        & Yes & 2.3\,min & 15.1 & 22.78 & 19.82 & 25.74 & 47.09 & 69.60 & 25.33 & 384.2 \\
    \quad \textit{1-sample median}                       &     &          &      & 33.57 & 46.02 & 21.11 & 42.93 & 63.92 & & \\
    \textbf{\method{}-Fast} (2\,ep, 3-sample)            & Yes & 38.3\,s  & 7.1  & 30.66 & 23.11 & 38.21 & 31.51 & 55.24 & 55.38 & 488.3 \\
    \quad \textit{1-sample median}                       &     &          &      & 55.27 & 80.41 & 30.13 & 29.14 & 48.05 & & \\
    \midrule
    OctoMap ($0.20\,\si{\meter}$, pruned)~\cite{hornung2013octomap} & No  & \textbf{3.6\,s} & 682.2  & 30.77 & 33.28 & 28.26 & 37.00 & 63.11 & 26.98  & 642.5 \\
    PLiNK (3-sample)~\cite{mcdermott2025plink}                      & No  & 18.0\,min       & \textbf{1.7} & 33.67 & 20.94 & 46.39 & 32.34 & 54.50 & 63.00  & 419.7 \\
    \quad \textit{1-sample median}                                  &     &                 &              & 64.01 & 92.38 & 35.64 & 27.77 & 45.10 &        &       \\
    Splat-LOAM (Default, 382k GS)~\cite{giacomini2025splatloam}     & Yes & 6.9\,min  & 19.9   & 57.57 & 67.01 & 48.14 & 19.44 & 41.19 & 53.35  & 641.8 \\
    Splat-LOAM (Hi-Res, 907k GS)~\cite{giacomini2025splatloam}      & Yes & 10.8\,min & 47.2   & 57.84 & 68.82 & 46.85 & 21.71 & 44.73 & 41.31  & \textbf{306.4} \\
    PIN-SLAM ($0.15\,\si{\meter}$ vox)~\cite{pan2024pinslam}        & Yes & 4.7\,min  & 386.8  & 63.27 & 105.41 & 21.12 & 40.14 & 58.28 & 49.19 & 415.5 \\
    PIN-SLAM ($0.30\,\si{\meter}$ vox)~\cite{pan2024pinslam}        & Yes & 2.6\,min  & 122.6  & 81.72 & 136.59 & 26.85 & 32.86 & 51.34 & 89.51 & 442.1 \\
    VDB-Fusion ($0.20\,\si{\meter}$)~\cite{vizzo2022vdbfusion}      & No  & 6.0\,s    & 84.4   & 84.24 & 138.38 & 30.11 & 31.23 & 48.40 & 139.39 & 471.7 \\
    GS-LiDAR (30k iters)~\cite{jiang2025gslidar}                    & No  & 33.2\,min & 653.9  & 159.50 & 243.87 & 75.14 & 8.35 & 19.66 & 190.80 & 750.5 \\
    \midrule
    \textit{Raw training scans (\texttt{fp32} XYZ)}                 & --- & ---       & \textit{231.3} & --- & --- & --- & --- & --- & --- & --- \\
    \bottomrule
  \end{tabular}
\end{table*}

\begin{table*}[t]
  \centering
  \caption{Full held-out novel-pose evaluation on \textbf{Evo, Finland}~\cite{oh2024forests} (Oxford Dense Forests, dense coniferous and mixed forest with S-shape loop closures, Hesai XT-32, 200 held-out poses).}
  \label{tab:bench_evo}
  \footnotesize
  \setlength{\tabcolsep}{3.5pt}
  \begin{tabular}{@{}l c r r r r r r r r r@{}}
    \toprule
    Method & Loop Cl. & Build & Map & C-$\ell_1$ $\downarrow$ & Comp $\downarrow$ & Acc $\downarrow$ & F@10 $\uparrow$ & F@20 $\uparrow$ & p50 $\downarrow$ & W1 $\downarrow$ \\
           &          &       & (MB) & (cm) & (cm) & (cm) & (\%) & (\%) & (cm) & (cm) \\
    \midrule
    \textbf{\method{}-HD} (8-bit, 3-sample)              & Yes & 15.2\,min & 62.6 & \textbf{17.55} & \textbf{16.20} & 18.91 & \textbf{56.70} & \textbf{77.79} & \textbf{25.82} & 434.1 \\
    \quad \textit{1-sample median}                       &     &           &      & 24.14 & 31.83 & \textbf{16.45} & 51.34 & 72.30 & & \\
    \textbf{\method{}-Standard} (8-bit, 3-sample)        & Yes & 5.8\,min  & 13.8 & 19.47 & 18.10 & 20.85 & 51.82 & 74.55 & 32.01 & 447.1 \\
    \quad \textit{1-sample median}                       &     &           &      & 26.91 & 35.81 & 18.01 & 46.56 & 68.87 & & \\
    \textbf{\method{}-Fast} (2\,ep, 3-sample)            & Yes & 1.5\,min  & 6.5  & 23.01 & 21.32 & 24.70 & 45.09 & 68.84 & 42.80 & 480.2 \\
    \quad \textit{1-sample median}                       &     &           &      & 36.50 & 51.89 & 21.12 & 39.65 & 61.51 & & \\
    \midrule
    OctoMap ($0.20\,\si{\meter}$, pruned)~\cite{hornung2013octomap} & No  & 12.6\,s   & 398.9        & 26.88 & 37.14 & 16.61 & 38.49 & 66.57 & 39.54 & 488.9 \\
    PLiNK (3-sample)~\cite{mcdermott2025plink}                      & No  & 18.0\,min & \textbf{1.7} & 28.76 & 17.15 & 40.37 & 32.44 & 57.18 & 66.39 & 562.7 \\
    \quad \textit{1-sample median}                                  &     &           &              & 51.70 & 71.45 & 31.96          & 27.64 & 48.23 &       &       \\
    PIN-SLAM ($0.15\,\si{\meter}$ vox)~\cite{pan2024pinslam}        & Yes & 5.9\,min  & 383.6  & 83.97 & 144.95 & 23.00 & 29.88 & 49.10 & 134.43 & 677.3 \\
    Splat-LOAM (Default, 273k GS)~\cite{giacomini2025splatloam}     & Yes & 9.0\,min  & 14.2   & 91.03 & 97.23  & 84.84 & 10.35 & 28.55 & 97.43  & 610.1 \\
    Splat-LOAM (Hi-Res, 879k GS)~\cite{giacomini2025splatloam}      & Yes & 14.0\,min & 45.7   & 95.51 & 106.61 & 84.42 & 13.24 & 31.63 & 72.65  & \textbf{369.3} \\
    PIN-SLAM ($0.30\,\si{\meter}$ vox)~\cite{pan2024pinslam}        & Yes & 3.7\,min  & 145.7  & 116.01 & 200.56 & 31.46 & 23.43 & 40.52 & 244.61 & 775.4 \\
    VDB-Fusion ($0.20\,\si{\meter}$)~\cite{vizzo2022vdbfusion}      & No  & \textbf{8.4\,s} & 108.9  & 130.05 & 217.16 & 42.95 & 19.35 & 33.38 & 386.97 & 858.7 \\
    GS-LiDAR (30k iters)~\cite{jiang2025gslidar}                    & No  & 157.9\,min & 1200.8 & 263.30 & 381.76 & 144.84 & 1.85 & 5.73 & 680.15 & 1206.4 \\
    \midrule
    \textit{Raw training scans (\texttt{fp32} XYZ)}                 & --- & ---        & \textit{651.7} & --- & --- & --- & --- & --- & --- & --- \\
    \bottomrule
  \end{tabular}
\end{table*}

\begin{table*}[t]
  \centering
  \caption{Full held-out novel-pose evaluation on \textbf{Oxford Spires \texttt{bodleian-library-02}}~\cite{tao2026oxfordspires} (pure historic stone architecture, $297\times 227\times 36\,\si{\meter}$, Hesai QT-64, 98 held-out poses across the 490 valid trajectory poses). Best values in \textbf{bold}.}
  \label{tab:bench_bodleian02}
  \footnotesize
  \setlength{\tabcolsep}{3.5pt}
  \begin{tabular}{@{}l c r r r r r r r r r@{}}
    \toprule
    Method & Loop Cl. & Build & Map & C-$\ell_1$ $\downarrow$ & Comp $\downarrow$ & Acc $\downarrow$ & F@10 $\uparrow$ & F@20 $\uparrow$ & p50 $\downarrow$ & W1 $\downarrow$ \\
           &          &       & (MB) & (cm) & (cm) & (cm) & (\%) & (\%) & (cm) & (cm) \\
    \midrule
    \textbf{\method{}-HD} (8-bit, 3-sample)              & Yes & 4.2\,min & 89.4  & \textbf{11.05} & \textbf{7.09} & 15.01 & 74.67 & \textbf{89.58} & \textbf{4.20} & 50.6 \\
    \quad \textit{1-sample median}                       &     &          &       & 11.36 & 10.58 & \textbf{12.15} & \textbf{74.76} & \textbf{89.58} & & \\
    \textbf{\method{}-Standard} (8-bit, 3-sample)        & Yes & 1.7\,min & 19.7  & 12.95 & 8.68  & 17.21 & 65.88 & 86.13 & 5.89 & 53.6 \\
    \quad \textit{1-sample median}                       &     &          &       & 13.28 & 12.67 & 13.88 & 67.04 & 86.32 & & \\
    \textbf{\method{}-Fast} (2\,ep, 3-sample)            & Yes & 27.9\,s  & 9.3   & 14.43 & 8.83  & 20.02 & 60.81 & 83.19 & 5.74 & 59.2 \\
    \quad \textit{1-sample median}                       &     &          &       & 13.99 & 13.70 & 14.28 & 67.76 & 84.70 & & \\
    \midrule
    PLiNK (3-sample)~\cite{mcdermott2025plink}                      & No  & 19.1\,min & \textbf{1.7} & 12.46 & 8.26  & 16.66 & 64.88 & 83.95 & 6.15  & \textbf{50.4} \\
    \quad \textit{1-sample median}                                  &     &           &              & 13.06 & 13.95 & 12.17 & 65.99 & 84.05 &       &      \\
    PIN-SLAM ($0.15\,\si{\meter}$ vox)~\cite{pan2024pinslam}        & Yes & 2.7\,min  & 218.6  & 16.37 & 17.94 & 14.81 & 73.58 & 86.88 & 4.46  & 89.9 \\
    OctoMap ($0.20\,\si{\meter}$, pruned)~\cite{hornung2013octomap} & No  & \textbf{3.1\,s} & 745.4  & 17.79 & 16.64 & 18.95 & 50.34 & 79.35 & 11.00 & 519.6 \\
    PIN-SLAM ($0.30\,\si{\meter}$ vox)~\cite{pan2024pinslam}        & Yes & 1.5\,min  & 61.1   & 21.24 & 21.92 & 20.55 & 71.24 & 84.25 & 4.86  & 68.2 \\
    VDB-Fusion ($0.20\,\si{\meter}$)~\cite{vizzo2022vdbfusion}      & No  & 3.9\,s    & 41.5   & 22.80 & 19.57 & 26.03 & 67.75 & 81.23 & 5.25  & 80.2 \\
    Splat-LOAM (Hi-Res, 416k GS)~\cite{giacomini2025splatloam}      & Yes & 8.8\,min  & 21.6   & 28.94 & 24.23 & 33.64 & 27.98 & 61.87 & 19.74 & 242.8 \\
    Splat-LOAM (Default, 375k GS)~\cite{giacomini2025splatloam}     & Yes & 5.3\,min  & 19.5   & 36.08 & 27.34 & 44.82 & 29.59 & 59.80 & 19.07 & 535.5 \\
    GS-LiDAR (30k iters)~\cite{jiang2025gslidar}                    & No  & 35.2\,min & 662.2  & 141.52 & 148.88 & 134.16 & 13.33 & 25.74 & 100.95 & 712.8 \\
    \midrule
    \textit{Raw training scans (\texttt{fp32} XYZ)}                 & --- & ---       & \textit{144.5} & --- & --- & --- & --- & --- & --- & --- \\
    \bottomrule
  \end{tabular}
\end{table*}

\begin{table*}[t]
  \centering
  \caption{Full held-out novel-pose evaluation on \textbf{Oxford Spires \texttt{new-college-03}}~\cite{tao2026oxfordspires} (historic architecture + parkland, Hesai QT-64, 129 held-out poses). PINGS~\cite{pan2025pings} uses 3$\times$ synchronized Alphasense RGB cameras in addition to LiDAR; all other methods are LiDAR-only.}
  \label{tab:bench_nc03}
  \footnotesize
  \setlength{\tabcolsep}{3.5pt}
  \begin{tabular}{@{}l c r r r r r r r r r@{}}
    \toprule
    Method & Loop Cl. & Build & Map & C-$\ell_1$ $\downarrow$ & Comp $\downarrow$ & Acc $\downarrow$ & F@10 $\uparrow$ & F@20 $\uparrow$ & p50 $\downarrow$ & W1 $\downarrow$ \\
           &          &       & (MB) & (cm) & (cm) & (cm) & (\%) & (\%) & (cm) & (cm) \\
    \midrule
    \textbf{\method{}-HD} (8-bit, 3-sample)              & Yes & 5.1\,min & 86.4 & \textbf{12.13} & \textbf{7.84} & 16.42 & 71.29 & \textbf{87.00} & 5.08 & 129.5 \\
    \quad \textit{1-sample median}                       &     &          &      & 12.87 & 11.85 & 13.88 & 70.71 & 86.20 & & \\
    \textbf{\method{}-Standard} (8-bit, 3-sample)        & Yes & 2.1\,min & 19.1 & 14.42 & 9.28  & 19.55 & 66.12 & 83.64 & 5.98 & 141.6 \\
    \quad \textit{1-sample median}                       &     &          &      & 15.39 & 14.54 & 16.24 & 66.19 & 82.74 & & \\
    \textbf{\method{}-Fast} (2\,ep, 3-sample)            & Yes & 27.6\,s  & 8.9  & 18.37 & 10.84 & 25.91 & 55.31 & 77.19 & 7.92 & 167.6 \\
    \quad \textit{1-sample median}                       &     &          &      & 19.73 & 19.21 & 20.26 & 59.15 & 76.96 & & \\
    \midrule
    PLiNK (3-sample)~\cite{mcdermott2025plink}                      & No  & 18.1\,min & \textbf{1.7} & 12.53 & 8.60 & 16.45 & 63.05 & 83.63 & 7.43 & 105.0 \\
    \quad \textit{1-sample median}                                  &     &           &              & 14.50 & 17.30 & \textbf{11.69} & 62.14 & 81.65 & & \\
    PIN-SLAM ($0.15\,\si{\meter}$ vox)~\cite{pan2024pinslam}        & Yes & 3.0\,min  & 223.4  & 15.00 & 15.49 & 14.51 & 70.17 & 85.47 & 5.44 & 65.4 \\
    PIN-SLAM ($0.30\,\si{\meter}$ vox)~\cite{pan2024pinslam}        & Yes & 1.8\,min  & 59.3   & 16.12 & 16.96 & 15.28 & 68.90 & 84.44 & 5.69 & \textbf{50.1} \\
    VDB-Fusion ($0.20\,\si{\meter}$)~\cite{vizzo2022vdbfusion}      & No  & \textbf{3.6\,s} & 36.5   & 18.51 & 18.36 & 18.66 & 65.91 & 81.30 & 6.10 & 64.2 \\
    OctoMap ($0.20\,\si{\meter}$, pruned)~\cite{hornung2013octomap} & No  & 3.8\,s    & 831.6  & 24.09 & 22.17 & 26.01 & 45.76 & 74.66 & 12.66 & 797.2 \\
    Splat-LOAM (Hi-Res, 1.11M GS)~\cite{giacomini2025splatloam}     & Yes & 13.2\,min & 57.7   & 30.77 & 23.31 & 38.24 & 32.61 & 61.73 & 18.46 & 162.4 \\
    Splat-LOAM (Default, 413k GS)~\cite{giacomini2025splatloam}     & Yes & 6.6\,min  & 21.5   & 38.55 & 27.04 & 50.05 & 30.50 & 55.90 & 20.41 & 537.7 \\
    GS-LiDAR (30k iters)~\cite{jiang2025gslidar}                    & No  & 33.4\,min & 652.3  & 117.03 & 121.74 & 112.31 & 14.72 & 28.50 & 97.65 & 621.9 \\
    \midrule
    PINGS (LiDAR + 3$\times$ RGB)~\cite{pan2025pings}               & Yes & 60.2\,min & 383.6  & 14.94 & 15.19 & 14.70 & \textbf{71.72} & 85.91 & \textbf{5.03} & 60.6 \\
    \midrule
    \textit{Raw training scans (\texttt{fp32} XYZ)}                 & --- & ---       & \textit{167.7} & --- & --- & --- & --- & --- & --- & --- \\
    \bottomrule
  \end{tabular}
\end{table*}